\pdfoutput=1
\documentclass{article}

\usepackage{microtype}
\usepackage{graphicx}
\usepackage{subcaption}
\usepackage{booktabs}
\usepackage{multirow}
\usepackage{placeins}
\usepackage[hyperfootnotes=false]{hyperref}

\usepackage[preprint]{icml2027}
\hypersetup{pdfsubject={Preprint}}
\renewenvironment{abstract}
  {\centerline{\large\bfseries Abstract}\vspace{0.02in}}
  {\par}

\usepackage{amsmath}
\usepackage{amssymb}
\usepackage{mathtools}
\usepackage{amsthm}
\usepackage[capitalize,noabbrev]{cleveref}

\theoremstyle{plain}
\newtheorem{theorem}{Theorem}[section]
\newtheorem{proposition}[theorem]{Proposition}

\theoremstyle{definition}

\theoremstyle{remark}

\icmltitlerunning{The Spectral Shortcut Trap in End-to-End Latent Diffusion}

\begin{document}

\twocolumn[
  \icmltitle{The Spectral Shortcut Trap: Why End-to-End Latent Diffusion\texorpdfstring{\\}{ }Lowers Loss but Hurts Generation}

  \icmlsetsymbol{corresponding}{*}
  \begin{icmlauthorlist}
    \icmlauthor{Yigui Feng}{nudt,roboparty}\qquad
    \icmlauthor{Mingzhe Liu}{szu,roboparty}\qquad
    \icmlauthor{Junhan Sun}{zju,roboparty}\qquad
    \icmlauthor{Yaojie Shen}{roboparty}\qquad
    \icmlauthor{Zhengxian Chen}{thu,skl,corresponding}
  \end{icmlauthorlist}

  \icmlaffiliation{nudt}{College of Computer Science and Technology, National\\University of Defense Technology, Changsha 410073, China\\}
  \icmlaffiliation{roboparty}{RoboParty Lab\\}
  \icmlaffiliation{szu}{the College of Computer Science and Software Engineering,\\Shenzhen University, Shenzhen, China\\}
  \icmlaffiliation{zju}{State Key Laboratory of CAD\&CG, Zhejiang University\\}
  \icmlaffiliation{thu}{School of Vehicle and Mobility, Tsinghua University,\\Beijing 100084, China\\}
  \icmlaffiliation{skl}{State Key Laboratory of Intelligent Green Vehicle and Mobility, Tsinghua University, Beijing 100084, China}

  \icmlkeywords{Latent Diffusion Models, Flow Matching, End-to-End Representation Learning, Spectral Collapse, Causal Mediation}

  \vskip 0.3in
]

\makeatletter
\def\icmlcorrespondingauthor@text{\textsuperscript{*}Zhengxian Chen}
\makeatother
\printAffiliationsAndNotice{\hspace*{-1.3em}}

\begin{abstract}
Jointly training a variational autoencoder (VAE) with a latent diffusion model aims to adapt the latent space for generation, but passing denoising gradients directly into the encoder lowers training loss while hurting sample quality. On ImageNet-1k ($256\times256$), flow-matching feedback into the SD-VAE encoder reduces the 400k-step loss of a SiT-B/2 generator $7.2\times$ ($0.929\to0.128$) while raising FID-50K from $38.07$ to $68.23$. We show that this failure follows directly from the linear-Gaussian risk of flow matching. For Gaussian latents with channel eigenvalues $\lambda_1,\dots,\lambda_C$, the Bayes velocity risk equals $\frac{\pi}{2}\sum_{i=1}^C\sqrt{\lambda_i}$, which is strictly Schur-concave at fixed trace and minimized when variance collapses onto a single channel. Although this quantity correlates positively with generation quality across frozen tokenizers, optimizing it through the encoder creates a \emph{spectral shortcut} that collapses minor channels even at small gradient weights. To test whether joint feedback destroys visual information or distorts latent coordinates, we freeze each degraded VAE, map its latents to a reference spectrum via an exact affine bijection before generator training, and invert the map before decoding. With reconstruction and mutual information unchanged, channel recoloring removes $50.5\%$--$81.6\%$ of the DINOv2-L degradation on ImageNet-1k ($58.5\%$ of full-dose FID-50K) and $59.5\%$--$61.1\%$ across 4- and 16-channel VAEs on Imagenette, with anisotropic targets consistently outperforming whitening as predicted by a first-order error-allocation analysis. When channel covariance is held fixed during joint training, collapse shifts to 2D spatial high frequencies, accounting for part of the remaining degradation.
\end{abstract}

\begin{figure*}[!t]
  \centering
  \includegraphics[width=0.99\textwidth]{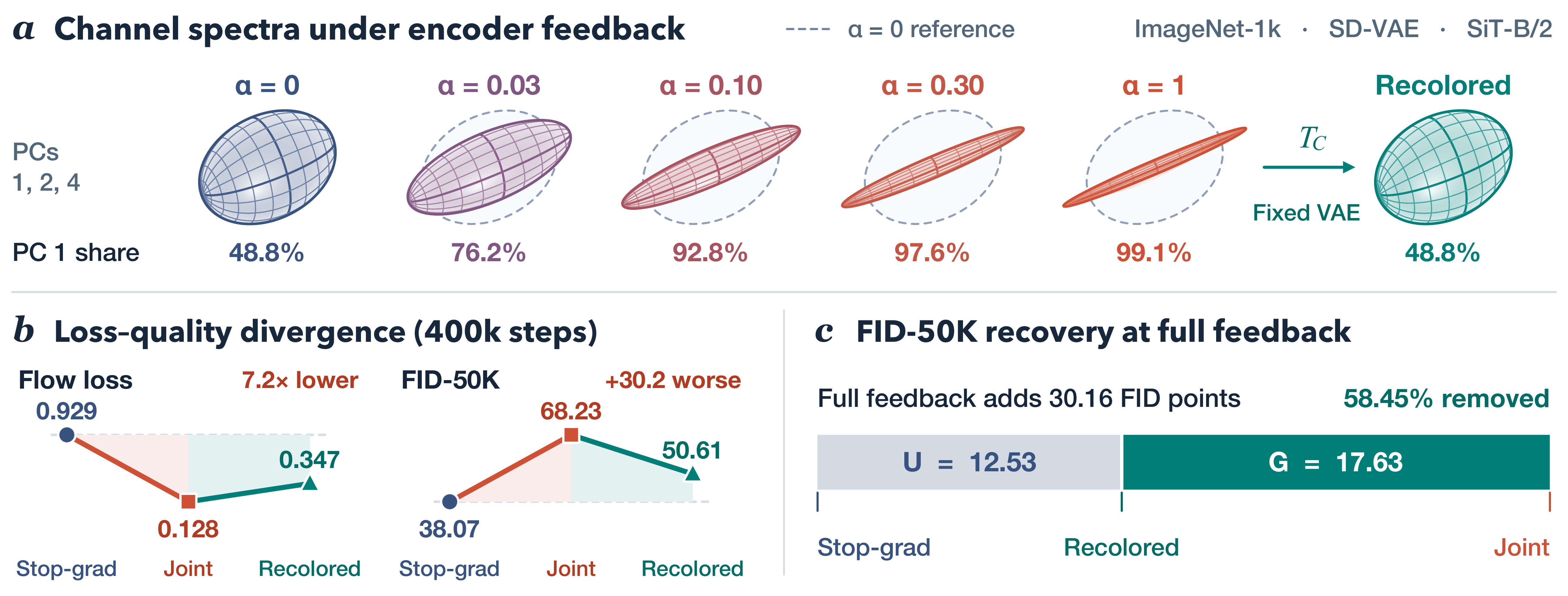}
  \caption{\textbf{Encoder feedback lowers flow loss but worsens generation, and over half of the degradation is coordinate geometry.}
  \textbf{(a)} For SD-VAE on ImageNet-1k (128k images), ellipsoids have radii $\sqrt{\lambda_i/\bar{\lambda}}$ along PCs 1, 2 and 4. Dashed outlines mark the stop-gradient reference. Recoloring ($T_{\mathcal C}$) restores this spectrum on the frozen $\alpha{=}1$ VAE.
  \textbf{(b)} Mean terminal flow loss and FID-50K across three paired SiT-B/2 seeds at 400k steps: full feedback cuts loss $7.2\times$ while raising FID by $30.16$, and recoloring lowers FID to $50.61$.
  \textbf{(c)} Recoloring removes $17.63$ ($G$) of the $30.16$ additional FID points, leaving $12.53$ ($U$).}
  \label{fig:teaser}
\end{figure*}

\section{Introduction}
\label{sec:intro}

Latent diffusion models split image generation into two stages: an autoencoder compresses pixels into a low-dimensional latent space \cite{kingma2014auto,rombach2022high,chen2025dcae}, and a diffusion or flow model learns to sample within that frozen space \cite{peebles2023scalable,lipman2023flow,liu2023flow,albergo2023building,ma2024sit,esser2024scaling}. Because reconstruction objectives do not reflect how easy latents are to denoise, recent methods align the autoencoder with generation using either external semantic teachers \cite{yu2025representation,yao2025reconstruction,skorokhodov2025improving,singh2025irepa} or end-to-end joint training of the autoencoder and generator \cite{leng2025repae,wang2025dsd,heek2026unified,zheng2026genfirst,zhang2026speediff}. Passing diffusion gradients into the encoder is the most direct form of joint adaptation.

Judged by training loss alone, direct feedback looks effective. On ImageNet-1k ($256\times256$) with a class-conditional SiT-B/2 trained for 400k steps, passing flow-matching gradients into the encoder reduces terminal loss $7.2\times$ relative to stop-gradient training ($0.929\to0.128$). Sample quality moves in the opposite direction (\cref{fig:teaser}b): FID-50K rises from $38.07$ to $68.23$, DINOv2-L Fr\'echet distance \cite{oquab2024dinov2} increases from $766.3$ to $1015.4$, and recall \cite{naeem2020reliable} drops more than threefold. Inspecting the latent covariance reveals severe channel concentration (\cref{fig:teaser}a): the leading eigenvalue's variance share rises from $48.8\%$ under stop-gradient training to $92.8\%$ at $10\%$ gradient feedback and $99.1\%$ under full feedback.

This behavior follows directly from the flow-matching objective rather than unstable optimization. For Gaussian latents, we show that the Bayes velocity risk takes the closed form $\frac{\pi}{2}\sum_{i=1}^C\sqrt{\lambda_i}$ in the channel eigenvalues (\cref{prop:schur}). Because the square root is strictly concave, this risk is strictly Schur-concave at fixed trace: concentrating variance into fewer channels lowers the loss, with diverging marginal pressure $\partial\mathcal{R}_{\mathrm{FM}}/\partial\lambda_i\propto\lambda_i^{-1/2}$ as minor modes shrink. An encoder exposed to diffusion gradients can therefore lower velocity error simply by collapsing minor channels, creating a \emph{spectral shortcut} \cite{geirhos2020shortcut}. Across $86$ frozen tokenizers, \citet{zhong2026viv} report that this same functional correlates positively with generation quality ($r=0.87$); once the encoder is optimized against it, however, the proxy inverts.

Spectral collapse alone does not tell us why sample quality drops. Poor generation could reflect \emph{lost visual information} in the autoencoder, or \emph{ill-conditioned coordinates} that hinder generator training and amplify errors during decoding. Existing stabilization methods (e.g., detached alignment \cite{leng2025repae}, target shrinkage \cite{wang2025dsd}, pixel-space Tweedie losses \cite{zhang2026speediff}, and prior-noise tying \cite{heek2026unified}) change the encoder's training trajectory and therefore cannot separate these two effects. Comparisons across different frozen tokenizers similarly mix mutual information $I(X;Z)$ with coordinate geometry, whereas latent preconditioning studies \cite{ahamed2026preconditioned,zhu2026morae,jeong2026rbldc,xu2026lldm} act on already well-conditioned encoders.

To separate coordinate geometry from information loss, we evaluate degraded VAEs post hoc using an invertible pointwise affine map. Freezing an autoencoder trained at feedback strength $\alpha\in[0,1]$, we map its latents to a reference spectrum, train a fresh generator in these recolored coordinates, and apply the inverse map before decoding. Because the bijection is exact, pixel reconstruction and $I(X;Z)$ remain unchanged across coordinate charts, isolating removable \emph{geometric harm} $G$ from unrecovered \emph{residual harm} $U$.

On both ImageNet-1k and Imagenette, coordinate geometry accounts for over half of the degradation. Recoloring the frozen degraded VAE removes $50.5\%$ of full-feedback DINOv2-L harm on ImageNet-1k ($58.5\%$ in FID-50K), $81.6\%$ at $\alpha=0.10$, and $59.5\%$--$61.1\%$ across 4- and 16-channel Imagenette VAEs, with similar recovery across guidance scales and samplers. As predicted by our error-allocation analysis (\cref{prop:duality}), matching the off-the-shelf pretrained spectrum (without a stop-gradient reference run) outperforms isotropic whitening, and flow-matching feedback degrades both SiT and U-Net generators. When we instead hold the 1D channel spectrum fixed during joint training, the encoder lowers flow risk by suppressing 2D spatial high frequencies, explaining why channel-only regularizers fail and why stabilized public VAEs (\textsc{GenFirst} vs.\ \textsc{REPA-E}) constrain both channel variance and spatial features.

Our contributions are threefold: (i) we derive the Schur-concave Gaussian risk of latent flow matching, show that isotropic spectra are only metastable under reconstruction regularization, and analyze first-order decoded error allocation between anisotropic targets and whitening (\cref{sec:theory}); (ii) we introduce an invertible spectral recoloring audit that separates coordinate ill-conditioning from non-invertible representation damage on a frozen VAE (\cref{sec:framework}); and (iii) we measure both terms across datasets, backbones, training objectives, and public end-to-end VAEs (\cref{sec:experiments}).

\section{Spectral Risk and Error Allocation}
\label{sec:theory}

\begin{figure*}[!t]
  \centering
  \includegraphics[width=0.99\textwidth]{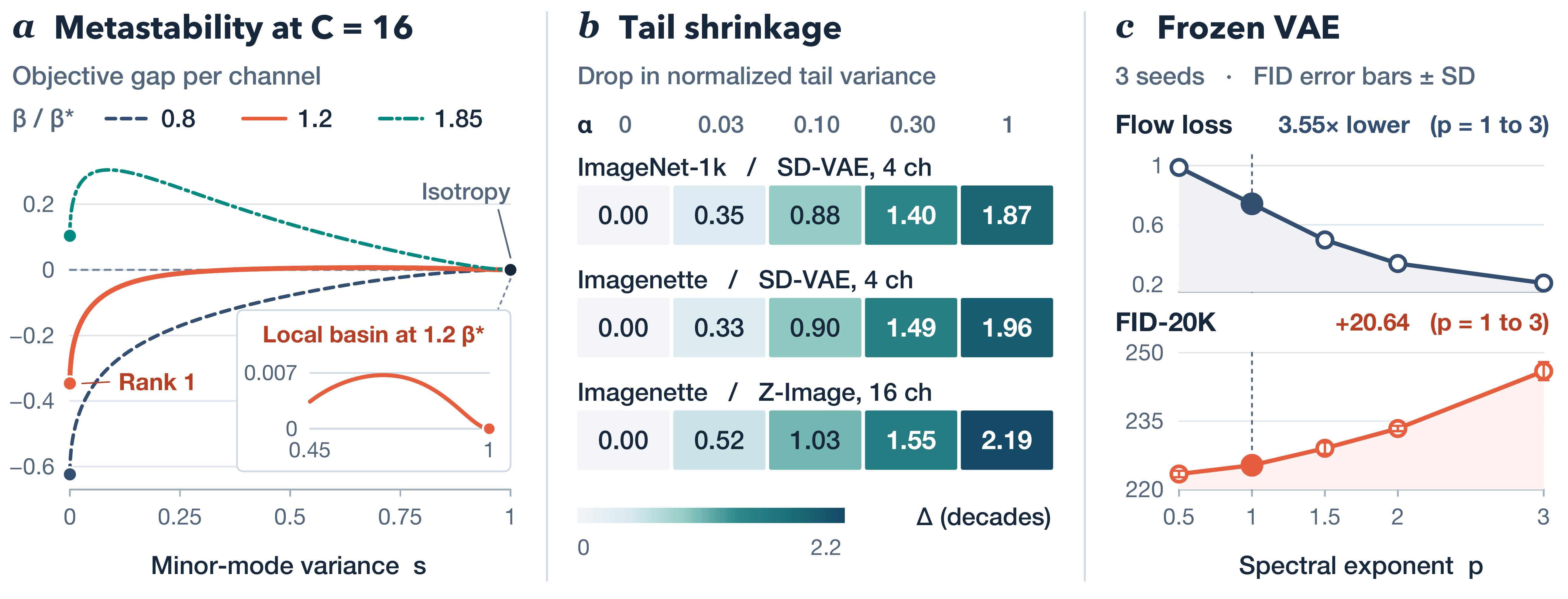}
  \caption{\textbf{Concentrating variance can lower the objective while worsening FID.}
  \textbf{(a)} Objective gap $[F_\beta(\mathbf{s})-F_\beta(\mathbf{1})]/C$ along $\mathbf{s}=(16-15s,s,\ldots,s)$. At $1.2\beta^*$, isotropy is a local minimum (inset), yet rank one has lower cost (\cref{prop:metastable}).
  \textbf{(b)} Tail shrinkage $\Delta=\log_{10}(\tilde{\lambda}_{\min,0}/\tilde{\lambda}_{\min,\alpha})$ is relative to each row's stop-gradient baseline.
  \textbf{(c)} Rescaling a frozen VAE's spectrum as $\lambda'_i\propto\lambda_i^p$ lowers flow loss but raises FID-20K as $p$ increases (three seeds).}
  \label{fig:theory}
\end{figure*}

\subsection{Problem Setup and Scaled Encoder Feedback}
\label{sec:setup}

A VAE with Gaussian encoder $E_\psi$ and decoder $D_\phi$ maps images to latents $z\in\mathbb{R}^{C\times H\times W}$. We summarize the latents by their per-token channel covariance $\Sigma_z$ (including posterior noise) with eigenvalues $\lambda_1\ge\dots\ge\lambda_C$. A velocity network $v_\theta$ is trained by linear flow matching \cite{lipman2023flow,liu2023flow,ma2024sit} on $z_t=(1-t)z+t\varepsilon$, $\varepsilon\sim\mathcal{N}(0,I)$, $t\sim\mathcal{U}[0,1]$:
\begin{equation}
  \mathcal{L}_{\mathrm{FM}}(\theta,\psi)=\mathbb{E}\big\|v_\theta(z_t,t,y)-(\varepsilon-z)\big\|_2^2.
  \label{eq:lfm}
\end{equation}
To vary feedback continuously, latents enter \cref{eq:lfm} as $\operatorname{sg}(z)+\alpha(z-\operatorname{sg}(z))$, where $\operatorname{sg}$ is stop-gradient. The forward pass is unchanged, while the encoder receives $\nabla_\psi\mathcal{L}_{\mathrm{VAE}}+\alpha\nabla_\psi\mathcal{L}_{\mathrm{FM}}$; $\alpha=0$ is standard two-stage training and $\alpha=1$ full joint training.

\subsection{Schur-Concave Flow Risk and Metastable Isotropy}
\label{sec:schur_metastable}

Even when $\alpha$ is small and total latent variance is bounded, flow-matching gradients favor low-rank channel spectra. Consider first a single Gaussian token.

\begin{proposition}[Flow-matching risk is Schur-concave]
\label{prop:schur}
Let $z\sim\mathcal{N}(0,\Sigma_z)$ on $\mathbb{R}^C$ with eigenvalues $\lambda$. The Bayes risk of linear flow matching is
\begin{equation}
  \mathcal{R}_{\mathrm{FM}}(\lambda)=\min_{v}\,\mathbb{E}\big\|v(z_t,t)-(\varepsilon-z)\big\|_2^2=\frac{\pi}{2}\sum_{i=1}^{C}\sqrt{\lambda_i}.
  \label{eq:rfm}
\end{equation}
Hence, at fixed trace, $\mathcal{R}_{\mathrm{FM}}$ is strictly Schur-concave: any more concentrated spectrum (in the majorization order) has strictly lower risk. The risk is maximal at isotropy and minimal, $\sqrt{C}$ times smaller, at rank one.
\end{proposition}

Each channel contributes the square root of its variance, so moving variance from a weak channel to a strong one always lowers the loss, and the pull $\partial\mathcal{R}_{\mathrm{FM}}/\partial\lambda_i=\pi/(4\sqrt{\lambda_i})$ is strongest on channels that are already small. For non-Gaussian latents, \cref{eq:rfm} is the risk of the best linear predictor and upper-bounds the Bayes risk (proofs in \cref{app:proofs}).

Adding a reconstruction objective stabilizes isotropy only locally. Consider a linear-Gaussian model in which channel $i$ carries signal power $s_i$ under unit noise with budget $\sum_i s_i=C$, and optimal linear decoding MSE $\sum_i(1+s_i)^{-1}$ is weighted by $\beta>0$.

\begin{proposition}[Isotropy is only metastable]
\label{prop:metastable}
Let $F_\beta(s)=\sum_{i=1}^C\big[\frac{\pi}{2}\sqrt{s_i}+\beta(1+s_i)^{-1}\big]$. Isotropy $s=\mathbf{1}$ is a strict local minimum for $\beta>\beta^*=\pi/2$ and unstable for $\beta<\beta^*$, yet rank-one collapse has strictly lower $F_\beta$ whenever $\beta<\beta_{\mathrm{cross}}(C)=\pi\frac{C+1}{\sqrt{C}(\sqrt{C}+1)}$. For every $C\ge2$, $\beta_{\mathrm{cross}}(C)>\beta^*$, and $\beta_{\mathrm{cross}}(C)\to2\beta^*$ as $C\to\infty$.
\end{proposition}

There is thus a range of reconstruction weights for which a well-conditioned encoder is locally stable but globally dominated by collapse (\cref{fig:theory}a). Pretrained encoders, whose spectra are already anisotropic, start outside the shallow basin around isotropy and can slide toward low rank under small $\alpha$.

\subsection{Decoded Error Allocation and Anisotropic Targets}
\label{sec:duality}

A lower velocity loss does not improve generated images because estimation errors occur in the generator's coordinates and are mapped back before decoding. Suppose the generator operates in rescaled principal coordinates with variances $\lambda'_i$ ($\sum_i\lambda'_i=C$) and incurs per-axis error variance $c\,(\lambda'_i)^\gamma$ ($\gamma\in[0,1)$), where $\gamma=0$ represents a uniform error floor and $\gamma=\frac12$ scales error proportionally to per-axis Bayes risk. Inverting back to decoder coordinates scales axis $i$ by $\sqrt{\lambda_i/\lambda'_i}$. Let $J_i$ denote the decoder's perceptual Jacobian sensitivity along axis $i$.

\begin{proposition}[Error allocation]
\label{prop:duality}
To first order, the decoded perceptual distortion is
\begin{equation}
  \Phi_\gamma(\lambda')=c\sum_{i=1}^{C}J_i\,\lambda_i\,(\lambda'_i)^{\gamma-1},
  \label{eq:phi_alloc}
\end{equation}
minimized at $\lambda'^\star_i\propto(J_i\lambda_i)^{1/(2-\gamma)}$. With uniform sensitivity, $\lambda'^\star\propto\lambda^{p^\star}$ with $p^\star=\frac{1}{2-\gamma}\in[\frac12,\frac23]$ for $\gamma\in[0,\frac12]$; for $\gamma=0$, whitening ($p=0$) is exactly as costly as no rescaling ($p=1$).
\end{proposition}

\cref{prop:duality} has two direct consequences. First, concentrating variance ($p>1$) starves minor axes, whose errors are amplified by $\sqrt{\lambda_i/\lambda'_i}$ upon inversion. Second, full whitening ($p=0$) under-allocates precision to dominant semantic axes; the optimal target spectrum is moderately anisotropic, close to that of a pretrained VAE.

\paragraph{Empirical verification.}
Measurements on real latents match these predictions (\cref{fig:theory}b--c). On Imagenette with a 16-channel Z-Image VAE, $\alpha=0.1$ (where diffusion gradients have median norm below $2\%$ of reconstruction gradients) halves effective rank \cite{roy2007effective} ($8.6\to4.4$) with negligible change in rFID, while $\alpha=1$ reduces effective rank to $1.2$. Measuring tail shrinkage by $\Delta=\log_{10}(\tilde{\lambda}_{\min,0}/\tilde{\lambda}_{\min,\alpha})$ with $\tilde{\lambda}_{\min}=C\lambda_{\min}/\operatorname{tr}\Sigma_z$, SD-VAE reaches $\sim 1.9$ decades at $\alpha=1$, and ImageNet-1k and Imagenette agree within $0.09$ decades across all doses. Within $5\text{k}$ steps on Imagenette Z-Image latents, a cross-fitted linear predictor also matches SiT token risk to within $0.001$ across $\alpha\in\{0,0.03,0.10,0.30,1\}$ ($1.322$ vs.\ $1.322$ at $\alpha=0$; $0.554$ vs.\ $0.554$ at $\alpha=1$), validating \cref{prop:schur} on real latents. Finally, rescaling a frozen healthy VAE as $\lambda'_i\propto\lambda_i^p$ (inverted before decoding) isolates coordinate effects without encoder drift: increasing $p$ from $1$ to $3$ lowers flow loss $3.55\times$ ($0.742\to0.209$) while raising FID-20K by $20.64$ points ($225.32\to245.96$; $4.72\times$ across $p\in[0.5,3]$), inverting the static VIV proxy \cite{zhong2026viv}.

\section{Counterfactual Spectral Recoloring Probe}
\label{sec:framework}

When feedback $\alpha>0$ degrades downstream generation, intrinsic damage inside $(E_{\psi_\alpha},D_{\phi_\alpha})$ is confounded with extrinsic ill-conditioning of the latent coordinates fed to the generator. To separate them with all autoencoder weights held fixed, we apply an invertible linear probe.

\paragraph{Recoloring.}
We freeze the degraded VAE $(E_{\psi_\alpha},D_{\phi_\alpha})$, compute its latent channel mean $m_\alpha$ and covariance $\Sigma_\alpha=V_\alpha\Lambda_\alpha V_\alpha^\top$ in FP64, and define a pointwise affine bijection that imposes a target spectrum $\Lambda_{\mathrm{tgt}}$:
\begin{equation}
  T_{\mathcal{M}}(z)=\Lambda_{\mathrm{tgt}}^{1/2}\Lambda_\alpha^{-1/2}V_\alpha^\top(z-m_\alpha).
  \label{eq:recolor}
\end{equation}
We compare four target \emph{charts} $\mathcal{M}$ on the identical frozen VAE: \textbf{native} $\mathcal{P}$ keeps the degraded spectrum ($\Lambda_\alpha$); \textbf{reference} $\mathcal{C}$ restores the spectrum $\Lambda_0$ of the matched stop-gradient VAE; \textbf{pretrained} $\mathcal{O}$ restores the spectrum of the off-the-shelf VAE before tuning, requiring no extra run; and \textbf{whitening} $\mathcal{W}$ equalizes all variances at the reference trace. For each pair $(\alpha,\mathcal{M})$, a fresh generator trains from scratch on $T_{\mathcal{M}}(z)$ with paired seeds, batch order and noise, and samples are decoded as $D_{\phi_\alpha}(T_{\mathcal{M}}^{-1}(\hat{z}))$ (\cref{alg:audit}). Since $T_{\mathcal{M}}$ is an exact bijection, reconstruction metrics and $I(X;Z)$ are identical across charts; only the coordinates seen by the generator differ.

\paragraph{Decomposing harm.}
With a sample-quality distance $D$ (DINOv2-L Fr\'echet distance \cite{oquab2024dinov2} as primary metric, plus FID \cite{heusel2017gans}, DINOv2-B, and recall and coverage \cite{naeem2020reliable}), let $D^{\alpha}_{\mathcal{M}}$ denote the distance on seed $s$ for feedback $\alpha$ and chart $\mathcal{M}$. The harm then splits as
\begin{equation}
  \underbrace{D^{\alpha}_{\mathcal{P}}-D^{0}_{\mathcal{P}}}_{H_s\ (\text{total})}=\underbrace{D^{\alpha}_{\mathcal{P}}-D^{\alpha}_{\mathcal{C}}}_{G_s\ (\text{geometric})}+\underbrace{D^{\alpha}_{\mathcal{C}}-D^{0}_{\mathcal{P}}}_{U_s\ (\text{residual})}.
  \label{eq:decomp}
\end{equation}
$G$ is geometric by construction. $U$ collects everything a linear channel map cannot undo, including lost information, spatial distortion and nonlinear geometry, so it bounds informational harm from above. We report the pooled share $R=\sum_sG_s/\sum_sH_s$ and, using thresholds fixed in advance, call harm predominantly geometric when $R\ge50\%$ and $G_s>0$ on every seed (\cref{app:protocol}).

\begin{algorithm}[!t]
  \caption{Counterfactual Spectral Recoloring Audit}
  \label{alg:audit}
  \begin{algorithmic}
    \STATE {\bfseries Input:} Frozen degraded VAE $(E_{\psi_\alpha}, D_{\phi_\alpha})$ from feedback $\alpha$; target spectrum $\Lambda_{\mathrm{tgt}} \in \{\Lambda_0, \Lambda_{\mathrm{init}}, \bar{\lambda}_0 I_C\}$; paired seeds $\mathcal{S} = \{1,2,3\}$.
    \STATE Compute FP64 posterior mean $m_\alpha$ and channel covariance $\Sigma_\alpha = \operatorname{Cov}(\mu_{\psi_\alpha}) + \operatorname{diag}(\mathbb{E}[\sigma_{\psi_\alpha}^2]) = V_\alpha \Lambda_\alpha V_\alpha^\top$.
    \STATE Construct bijection $T_{\mathcal{M}}$ and inverse $T_{\mathcal{M}}^{-1}$ via \cref{eq:recolor}.
    \FOR{seed $s \in \mathcal{S}$ and chart $\mathcal{M} \in \{\mathcal{P}, \mathcal{C}, \mathcal{O}, \mathcal{W}\}$}
      \STATE Train generator $v_{\theta_s}$ from scratch on $\tilde{z} = T_{\mathcal{M}}(z)$ with paired batch/noise streams under BF16 math SDPA.
      \STATE Sample $\hat{\tilde{z}} \sim p_{\theta_s}^{\mathrm{EMA}}$ and decode $\hat{x} = D_{\phi_\alpha}(T_{\mathcal{M}}^{-1}(\hat{\tilde{z}}))$.
    \ENDFOR
    \STATE {\bfseries Output:} Paired harm $H_s = G_s + U_s$ (\cref{eq:decomp}) and geometric share $R = \sum_s G_s / \sum_s H_s$.
  \end{algorithmic}
\end{algorithm}

\section{Experiments}
\label{sec:experiments}

\begin{figure*}[!t]
  \centering
  \includegraphics[width=0.99\textwidth]{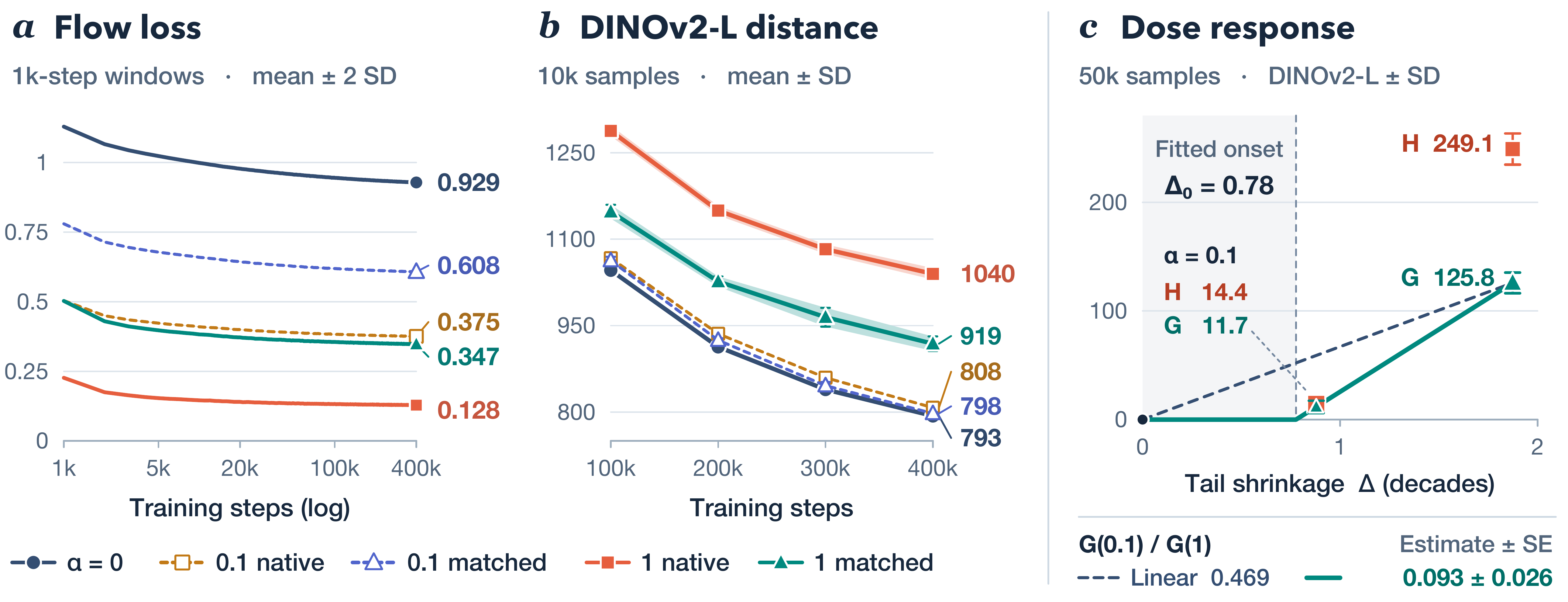}
  \caption{\textbf{Training dynamics and geometric recovery on ImageNet-1k.}
  \textbf{(a)} Median flow loss in 1k-step windows (mean $\pm 2$ SD across three paired seeds). All 15 runs train stably, and the loss ordering is the reverse of the quality ordering.
  \textbf{(b)} DINOv2-L distance improves in all five conditions (10k samples per checkpoint, mean $\pm$ SD).
  \textbf{(c)} Total ($H$) and removable ($G$) harm at 400k steps (50k samples, mean $\pm$ SD). The solid line fits $G$ at the two nonzero doses. The dashed line assumes proportionality to $\Delta$.}
  \label{fig:imagenet}
\end{figure*}

\begin{table*}[!t]
  \caption{\textbf{ImageNet-1k results at 400k steps.} Means over three paired SiT-B/2 seeds (50k samples per run, SDE-250, CFG $1.0$, EMA $0.9999$). SDs for $H$ and $G$ use paired differences. The 100k branch is independent.}
  \label{tab:imagenet_main}
  \centering
  \small
  \setlength{\tabcolsep}{3pt}
  \begin{tabular*}{\textwidth}{@{\extracolsep{\fill}}llcccccc@{}}
    \toprule
    Dose and chart & $\tilde{\lambda}_{\min}$ / rFID & Loss & FID-50K $\downarrow$ & DINOv2-L $\downarrow$ & DINOv2-B $\downarrow$ & Recall $\uparrow$ & Coverage $\uparrow$ \\
    \midrule
    $(0,\mathcal{P})$ Stop-grad & $0.5248$ / $1.60$ & $0.9286$ & $\mathbf{38.07}$ & $\mathbf{766.26}$ & $\mathbf{688.46}$ & $\mathbf{0.2960}$ & $\mathbf{0.0466}$ \\
    $(1,\mathcal{P})$ Native & $0.0070$ / $3.26$ & $\mathbf{0.1283}$ & $68.23$ & $1015.41$ & $1023.68$ & $0.0894$ & $0.0284$ \\
    $(1,\mathcal{C})$ Matched & $0.0070$ / $3.26$ & $0.3473$ & $\mathbf{50.61}$ & $\mathbf{889.59}$ & $\mathbf{853.93}$ & $\mathbf{0.2101}$ & $\mathbf{0.0354}$ \\
    $(0.1,\mathcal{P})$ Native & $0.0692$ / $1.71$ & $0.3754$ & $39.50$ & $780.65$ & $709.18$ & $0.2770$ & $0.0451$ \\
    $(0.1,\mathcal{C})$ Matched & $0.0692$ / $1.71$ & $0.6076$ & $\mathbf{38.04}$ & $\mathbf{768.91}$ & $\mathbf{696.65}$ & $\mathbf{0.2919}$ & $0.0449$ \\
    \bottomrule
  \end{tabular*}\par
  \smallskip
  \footnotesize
  \begin{tabular*}{\textwidth}{@{\extracolsep{\fill}}lll@{}}
    & DINOv2-L & FID-50K \\
    \midrule
    $\alpha=1$ & $H=249.15\pm14.38$, $G=125.82\pm9.50$, $\mathbf{R=50.50\%}$ & $H=30.16\pm1.35$, $G=17.63\pm0.99$, $\mathbf{R=58.45\%}$ \\
    $\alpha=0.1$ & $H=14.39\pm0.67$, $G=11.74\pm5.67$, $\mathbf{R=81.62\%}$ & $H=1.43$, $G=1.46$, $\mathbf{R=102.50\%}$ \\
    100k branch & $H=246.53$, $G=121.53$, $\mathbf{R=49.30\%}$ & $38.25$ / $68.11$ / $\mathbf{50.87}$ (first three arms) \\
    \bottomrule
  \end{tabular*}
\end{table*}

Our experiments measure removable geometric harm and dose response on ImageNet-1k (\cref{sec:main_audit}), test cross-VAE generalization and target spectra on Imagenette (\cref{sec:cross_arch}), separate backbone from objective effects in a $2\times2$ factorial (\cref{sec:2x2}), and examine alternative fixes, spatial evasion, and stabilized public VAEs (\cref{sec:residual,sec:public_audit}).

\subsection{Geometric Harm and Dose Response on ImageNet-1k}
\label{sec:main_audit}

We train 15 class-conditional SiT-B/2 generators on ImageNet-1k ($256\times256$, $4\times32\times32$ SD-VAE latents) across five arms and three paired seeds for 400k steps, evaluating 50k samples per run (\cref{app:imagenet_seeds}). All runs use exact BF16 math SDPA rather than fused BF16 FlashAttention kernels \cite{qiu2026flash,chen2026bf16}: under fused kernels, extreme anisotropy triggers late-stage divergence on $3/3$ seeds of $(1,\mathcal{P})$ ($156\text{k}$--$207\text{k}$ steps) and $2/3$ seeds of $(1,\mathcal{C})$ ($295\text{k}$--$345\text{k}$ steps), whereas math SDPA completes $15/15$ runs cleanly with worst post-$20\text{k}$ window clipping $\le 7.7\%$ (\cref{app:protocol}, \cref{tab:imagenet_health}).

\paragraph{Full feedback.}
All 15 runs converge smoothly (\cref{fig:imagenet}a), ruling out training instability as the source of degradation. Full feedback lowers terminal loss $7.2\times$ yet adds $249.2$ DINOv2-L and $30.16$ FID points (\cref{tab:imagenet_main}). In PRDC, $(1,\mathcal{P})$ raises precision ($0.530\to0.626$) and density ($0.630\to0.923$) while cutting recall more than threefold ($0.296\to0.089$) and coverage ($0.0466\to0.0284$), indicating mode contraction toward the dominant axis rather than off-manifold noise. Recoloring the same frozen VAE removes $50.5\%$ of DINOv2-L harm ($45.1\%$--$55.5\%$ per seed), $50.6\%$ of DINOv2-B harm ($1023.7\to853.9$), and $58.5\%$ of FID harm, restoring recall to $0.210$ and improving coverage on every seed. This ordering holds at every checkpoint (\cref{fig:imagenet}b), and nine independent runs branched at 100k reproduce all endpoints within $0.4\%$.

\begin{figure*}[!t]
  \centering
  \includegraphics[width=0.99\textwidth]{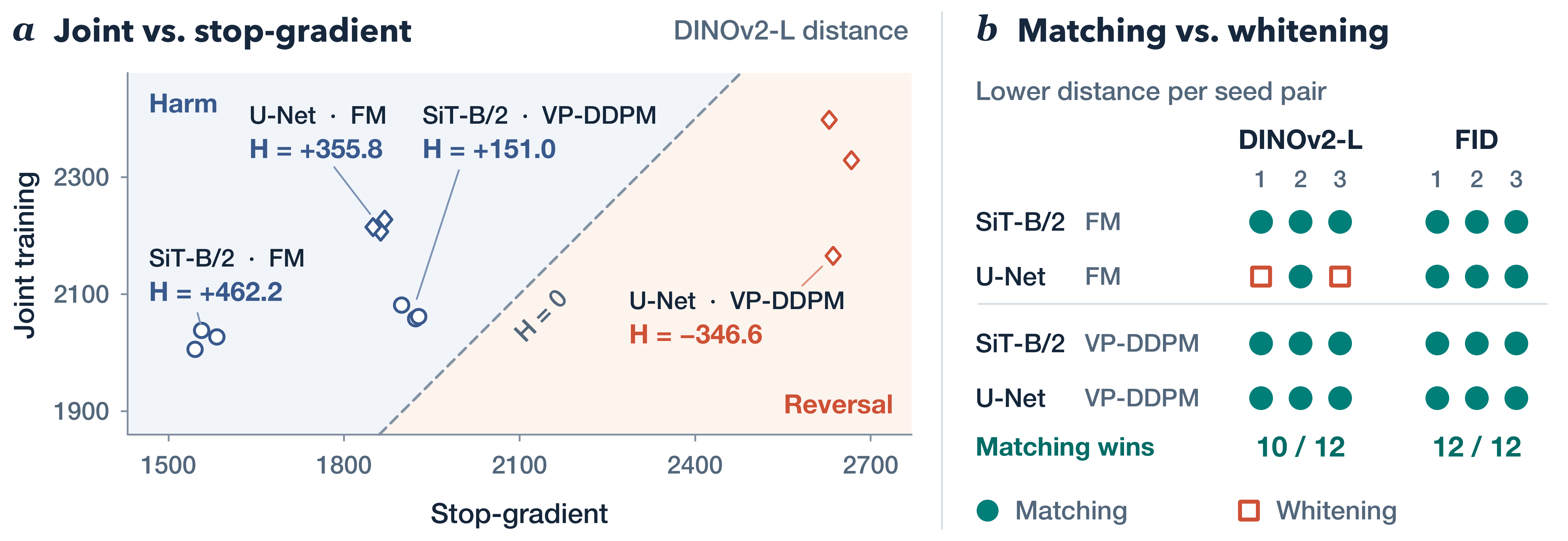}
  \caption{\textbf{Only U-Net with VP-DDPM reverses the effect of feedback on Imagenette.}
  \textbf{(a)} Each point compares one seed's DINOv2-L distances for the joint and stop-gradient Z-Image VAEs in native PCA coordinates. Labels give mean harm $H$ over three seeds.
  \textbf{(b)} Each symbol marks the lower distance for a seed pair. Reference matching beats whitening in 10 of 12 pairs for DINOv2-L and all 12 for FID.}
  \label{fig:2x2}
\end{figure*}

\paragraph{Weak feedback.}
At $\alpha=0.1$ the spectrum has already moved almost halfway ($\Delta=0.88$ of $1.87$ decades), yet the harm is small ($14$ DINOv2-L, $1.4$ FID points) and recoloring removes $81.6\%$ of it, restoring FID to $38.0$. Harm grows far more slowly than shrinkage: $\bar{G}(0.1)/\bar{G}(1)=0.09\pm0.03$, over 14 standard errors below the proportional prediction $0.47$ (\cref{fig:imagenet}c), suggesting a threshold near $0.8$ decades.

\begin{table}[!t]
  \caption{\textbf{Cross-VAE recovery.} Imagenette runs use SiT-B/2, 200k steps and 5k samples per seed. $H$, $G$ and $N$ use DINOv2-L. Positive $N$ denotes improvement over the stop-gradient baseline.}
  \label{tab:imagenette_cross}
  \centering
  \footnotesize
  \setlength{\tabcolsep}{1.7pt}
  \begin{tabular*}{\columnwidth}{@{\extracolsep{\fill}}lrrrr@{}}
    \toprule
    VAE seed / chart & $H$ & $G$ & $R=G/H$ & FID $\downarrow$ \\
    \midrule
    \multicolumn{5}{@{}l}{\emph{Z-Image, 16 ch., $\alpha=1$ (baseline FID $103.9$, $D=1564.7$)}} \\
    1, reference $\mathcal C$ & $461.6$ & $+281.8$ & $\mathbf{61.1\%}$ & $\mathbf{124.4}$ \\
    1, pretrained $\mathcal O$ & $461.6$ & $+275.3$ & $\mathbf{59.6\%}$ & $125.1$ \\
    1, whitening $\mathcal W$ & $461.6$ & $+234.3$ & $50.8\%$ & $136.5$ \\
    1, Fourier $\mathcal F$ & $461.6$ & $+202.9$ & $44.0\%$ & $137.9$ \\
    2, reference $\mathcal C$ & $445.3$ & $+264.9$ & $\mathbf{59.5\%}$ & $\mathbf{123.8}$ \\
    2, pretrained $\mathcal O$ & $445.3$ & $+253.8$ & $\mathbf{57.0\%}$ & $126.0$ \\
    \midrule
    \multicolumn{5}{@{}l}{\emph{SD-VAE, 4 channels ($R$ at best checkpoint / 200k)}} \\
    $\alpha=1.00$, ref.\ $\mathcal C$ & $514.2$ & $+307.1$ & $\mathbf{59.7\%}$ / $61.7\%$ & $131.2$ \\
    $\alpha=0.30$, ref.\ $\mathcal C$ & $308.5$ & $+201.0$ & $\mathbf{65.2\%}$ / $68.2\%$ & $116.4$ \\
    $\alpha=0.10$, ref.\ $\mathcal C$ & $101.9$ & $+71.7$ & $\mathbf{70.4\%}$ / $79.5\%$ & $107.8$ \\
    \midrule
    \multicolumn{5}{@{}l}{\emph{Net gain $N = D(0,\mathcal P)-D(\alpha,\mathcal C)$ and positive seeds}} \\
    \multicolumn{2}{@{}l}{Z-Image seed 1, $\alpha=0.03$} & \multicolumn{2}{r}{$+9.18\pm3.49$} & $3/3$ \\
    \multicolumn{2}{@{}l}{Z-Image seed 2, $\alpha=0.03$} & \multicolumn{2}{r}{$+13.31\pm15.18$} & $2/3$ \\
    \multicolumn{2}{@{}l}{ImageNet-1k, $\alpha=0.10$} & \multicolumn{2}{r}{$-2.64\pm5.01$} & $1/3$ \\
    \bottomrule
  \end{tabular*}
\end{table}

\subsection{Cross-VAE Generalization and Target Spectra}
\label{sec:cross_arch}

On Imagenette, recoloring removes over half of the DINOv2-L degradation on two independently tuned 16-channel Z-Image VAEs and across all three doses on the 4-channel SD-VAE (\cref{tab:imagenette_cross}). Recovery persists under classifier-free guidance and alternative samplers: raising guidance from $\text{CFG}=1.0$ to $1.5$ and $3.0$ lowers baseline FID from $103.9$ to $65.6$--$65.9$ and $37.1$--$37.6$, yet full feedback still adds $492$--$531$ DINOv2-L points, of which $\mathcal{C}$ removes $58.2\%$--$63.0\%$ ($65.8\%$--$74.5\%$ in FID) across both VAE seeds; two alternative ODE/SDE samplers yield $64.4\%$--$68.7\%$ DINOv2-L recovery ($68.1\%$--$74.2\%$ FID). Matching the \emph{pretrained} spectrum $\mathcal{O}$, which requires no stop-gradient run, recovers $57.0\%$--$59.6\%$ and beats whitening on the first VAE by $41.1$ DINOv2-L and $11.4$ FID points, consistent with \cref{prop:duality}. Recoloring repairs collapsed latents rather than improving healthy ones: mild feedback plus recoloring gives no consistent net gain over stop-gradient training, and flattening a healthy spectrum ($p=0.5$) worsens DINOv2-L distance by $41.0$.

\begin{table*}[!t]
  \caption{\textbf{Backbone and objective on Imagenette.} Each of 48 runs uses 200k steps, batch size 32, EMA $0.999$ and 5k samples. Positive differences favor matching. Parentheses count paired wins over whitening.}
  \label{tab:2x2}
  \centering
  \footnotesize
  \setlength{\tabcolsep}{2.1pt}
  \begin{tabular*}{\textwidth}{@{\extracolsep{\fill}}llcrrrrccrr@{}}
    \toprule
    & & & \multicolumn{4}{c}{DINOv2-L distance $\downarrow$} & \multicolumn{2}{c}{Recovery} & \multicolumn{2}{c}{$D(\mathcal W)-D(\mathcal C)$} \\
    \cmidrule(lr){4-7}\cmidrule(lr){8-9}\cmidrule(l){10-11}
    Backbone & Objective & $H$ (mean $\pm$ SD) & $(0,\mathcal P)$ & $(1,\mathcal P)$ & $(1,\mathcal C)$ & $(1,\mathcal W)$ & $R_{\mathcal C}$ & $R_{\mathcal W}$ & DINOv2-L & FID \\
    \midrule
    SiT-B/2 & FM & $+462.19\pm18.68$ & $1561.4$ & $2023.6$ & $\mathbf{1741.9}$ & $1790.7$ & $\mathbf{60.9\%}$ & $50.4\%$ & $\mathbf{+48.81}$ (3/3) & $\mathbf{+13.29}$ (3/3) \\
    U-Net & FM & $+355.84\pm10.56$ & $1860.5$ & $2216.3$ & $2052.9$ & $2052.7$ & $45.9\%$ & $46.0\%$ & $-0.14$ (1/3) & $\mathbf{+5.71}$ (3/3) \\
    SiT-B/2 & VP-DDPM & $+151.03\pm27.76$ & $1916.0$ & $2067.0$ & $\mathbf{1979.7}$ & $2049.4$ & $\mathbf{57.8\%}$ & $11.7\%$ & $\mathbf{+69.69}$ (3/3) & $\mathbf{+11.75}$ (3/3) \\
    U-Net & VP-DDPM & $\mathbf{-346.57\pm119.82}$ & $2644.0$ & $2297.4$ & $\mathbf{2734.9}$ & $2831.6$ & --- & --- & $\mathbf{+96.74}$ (3/3) & $\mathbf{+4.31}$ (3/3) \\
    \bottomrule
  \end{tabular*}
\end{table*}

\subsection{Backbone and Objective Attribution}
\label{sec:2x2}

A compact U-Net trained with VP-DDPM initially gave lower DINOv2-L distance on the joint VAE than on the stop-gradient VAE. To separate architecture from objective, we cross SiT-B/2 (130.6M parameters) and U-Net (15.7M) with flow matching (FM, Heun-250) and VP-DDPM ($\varepsilon$-prediction, DDIM-250) \cite{ho2020denoising,song2021denoising} on the same frozen Z-Image VAEs across four charts and three paired seeds (48 runs; \cref{tab:2x2,tab:part2_per_seed}).

Under FM, feedback degrades both backbones on all three seeds, and recoloring removes $60.9\%$ (SiT) and $45.9\%$ (U-Net) of the harm. SiT-B/2 also degrades under VP-DDPM, where anisotropic matching recovers $57.8\%$ while whitening recovers only $11.7\%$ ($+69.7$ DINOv2-L and $+11.8$ FID penalty across $3/3$ seeds): uniform $\varepsilon$-prediction allocates capacity across minor whitened channels whose inverse scaling under-weights dominant semantic axes (\cref{prop:duality}). Reversal occurs only when U-Net is paired with VP-DDPM (\cref{fig:2x2}a), driven by failure of the baseline: stop-gradient latents degrade to $2644$ DINOv2-L ($245.7$ FID) when a $15.7\text{M}$ U-Net predicts high-variance noise across 16 active channels, whereas a smaller SiT-S/2 under FM still favors stop-gradient training. Even in the reversed cell, matching beats whitening by $96.7$ DINOv2-L points, winning all 12 paired FID comparisons across the grid (\cref{fig:2x2}b).

\subsection{Alternative Fixes and Spatial High-Frequency Evasion}
\label{sec:residual}

\begin{table}[!t]
  \caption{\textbf{Why alternative fixes fail on Imagenette} (16-ch Z-Image VAE; details in \cref{app:diagnostics}). Neither post-hoc patches nor channel-only penalties resolve the shortcut.}
  \label{tab:fail_fixes}
  \centering
  \scriptsize
  \setlength{\tabcolsep}{2pt}
  \begin{tabular*}{\columnwidth}{@{\extracolsep{\fill}}lll@{}}
    \toprule
    Intervention & Direct effect & Outcome \\
    \midrule
    Loss reweighting & Clip $100\%{\to}0.27\%$ & DINO-L $+45.3$ / $+335.6$ \\
    Dopri5 ODE solver & KL $2917{\to}550$ ($p{=}3$) & DINO-L worsens $+144.7$ \\
    Noise floor $\sigma{=}0.05$ & Fixed / learnable & rFID $1.87\times$ / norm blowup \\
    1D $\log\det\Sigma_z$ loss & Rank $1.31{\to}9.99$ & L1 $0.062$, FID $263.3$ \\
    Exact 1D bridge & 1D risk $1.00\times$ & HF $-31.8\text{ pp}$, $R{=}25.6\%$ \\
    \bottomrule
  \end{tabular*}
\end{table}

Channel recoloring leaves $39\%$--$50\%$ of full-feedback harm in $U$. Before examining $U$, \cref{tab:fail_fixes} evaluates four simpler interventions (\cref{app:diagnostics}). Reweighting the quadratic loss without rescaling generator inputs reduces gradient clipping from $100\%$ to $0.27\%$ yet worsens DINOv2-L by $+45.3$ and $+335.6$ points, showing that the generator requires well-conditioned \emph{inputs} rather than rescaled loss gradients. Upgrading ODE integration to adaptive Dopri5 lowers terminal Gaussian KL mismatch from $2917.2$ to $550.2$ on $p=3$ latents yet worsens DINOv2-L by $+144.7$, and transplanting empirical second-order covariance errors onto ground-truth latents raises decoded DINOv2-L only from $26.2$ to $100.7$ (versus $2593.3$ for generated samples). Along with the failure of decoder retraining and OT re-coupling, these results indicate that ill-conditioned coordinates impair velocity estimation across the trajectory rather than terminal variance alone. Fixed posterior noise ($\sigma=0.05$) degrades rFID $1.87\times$, while learnable noise is bypassed via signal-norm inflation ($4.3\times10^{-5}\times$ noise-to-signal).

\begin{figure*}[!t]
  \centering
  \includegraphics[width=0.99\textwidth]{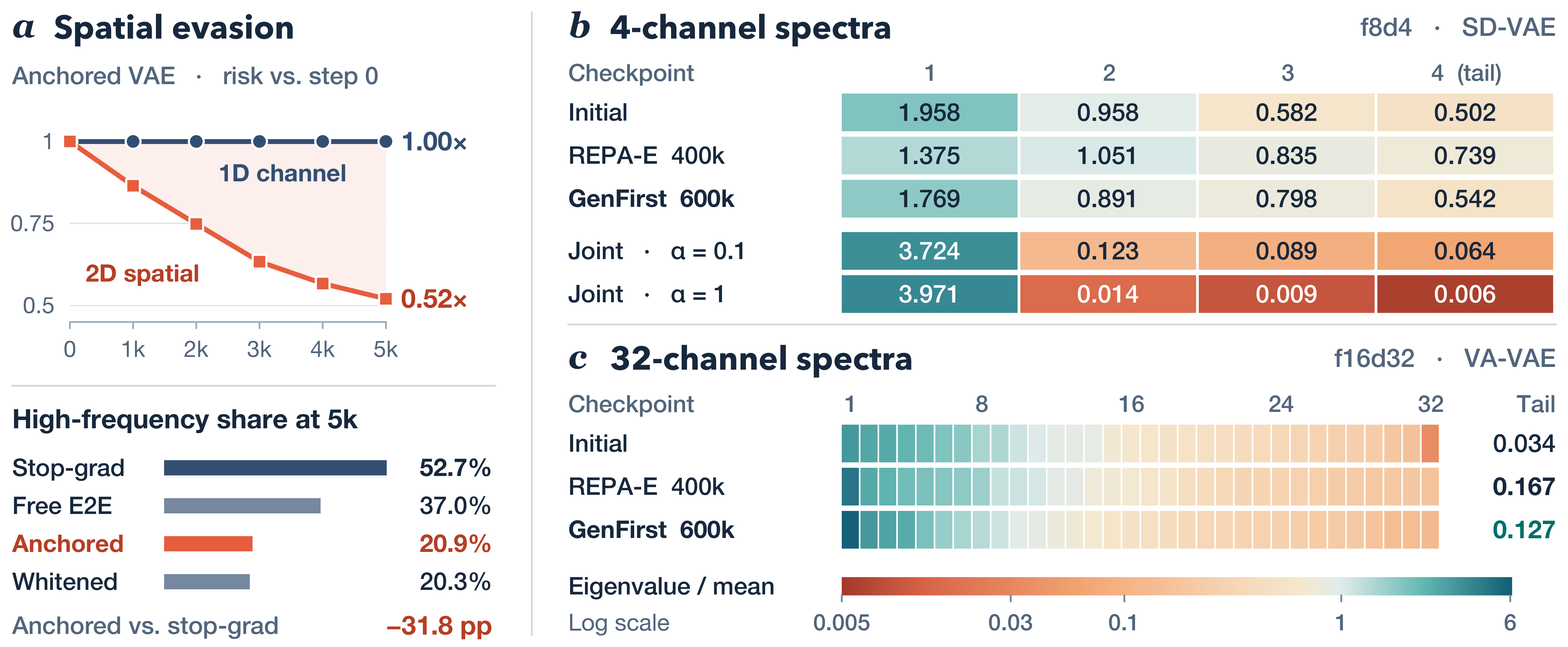}
  \caption{\textbf{Spatial effects of channel anchoring and spectra of public VAEs.}
  \textbf{(a)} With channel anchoring, spatial Gaussian risk falls to $0.52$ of step $0$ while channel risk stays constant; at 5k steps the high-frequency share is $20.9\%$ vs.\ $52.7\%$ under stop-gradient.
  \textbf{(b, c)} Ordered covariance eigenvalues $\lambda_i/\bar{\lambda}$ share a logarithmic color scale; the last two rows in \textbf{(b)} show unregularized joint training.}
  \label{fig:residual_public}
\end{figure*}

Constraining the channel spectrum during joint training also fails to prevent collapse. Soft penalties on $\log\det\Sigma_z$ or capacity floors restore effective rank ($1.31\to9.99$) at the cost of worse reconstruction L1 ($0.052\to0.062$) and FID ($236.4\to263.3$). Even an exact differentiable covariance bridge that holds 1D channel risk at its initial value ($1.3104$) shifts collapse into spatial correlations (\cref{fig:residual_public}a): 2D spatial Gaussian risk drops by half ($0.9611\to0.5003$), the high-frequency share falls $31.8$ percentage points below the stop-gradient control ($52.7\%\to20.9\%$), and subsequent channel recoloring recovers only $25.6\%$. Post-hoc 2D Fourier matching likewise recovers less than channel matching ($44.0\%$ vs.\ $61.1\%$, \cref{tab:imagenette_cross}). Residual $U$ is therefore consistent with non-invertible spatial smoothing and feature drift, though $U$ upper-bounds rather than isolates lost information.

\subsection{Spectral Audit of Public End-to-End VAEs}
\label{sec:public_audit}

\textsc{REPA-E} \cite{leng2025repae} detaches denoising gradients from the encoder, whereas \textsc{GenFirst} \cite{zheng2026genfirst} retains them ($\alpha=0.1$ for 400k steps, decaying to $0.01$ by 600k) alongside latent entropy regularization and dense DINOv2 alignment. Across eight comparisons against initialization and \textsc{REPA-E}, public \textsc{GenFirst} checkpoints trigger zero shrinkage flags (\cref{tab:public_vaes,tab:public_corr}): their normalized tail variance sits only $0.09$--$0.13$ decades below \textsc{REPA-E} after 600k steps (\cref{fig:residual_public}b--c), whereas an unregularized SD-VAE loses $0.90$ decades within 5k steps at $\alpha=0.1$. Latent entropy bounds the 1D channel tail while dense feature alignment limits 2D spatial smoothing.

\begin{table}[!t]
  \caption{\textbf{Public VAE covariance spectra} on 9,469 Imagenette images. Flags indicate a $\ge20\%$ rank$/C$ drop, tail below half or top share up $\ge0.10$ relative to \textsc{REPA-E}.}
  \label{tab:public_vaes}
  \centering
  \footnotesize
      \setlength{\tabcolsep}{1pt}
      \begin{tabular*}{\columnwidth}{@{\extracolsep{\fill}}llcccc@{}}
        \toprule
        VAE & Checkpoint & Rank$/C$ & $\tilde{\lambda}_{\min}$ & Top share & Flags \\
        \midrule
        \multirow{3}{*}{\texttt{f8d4}} & Initial & $0.8578$ & $0.5017$ & $0.4896$ & --- \\
         & \textsc{REPA-E} 400k & $0.9714$ & $0.7388$ & $0.3438$ & --- \\
         & \textsc{GenFirst} 600k & $0.9062$ & $0.5420$ & $0.4422$ & \textbf{0/3} \\
        \midrule
        \multirow{3}{*}{\texttt{f16d32}} & Initial & $0.6997$ & $0.0344$ & $0.1044$ & --- \\
         & \textsc{REPA-E} 400k & $0.6660$ & $0.1667$ & $0.1505$ & --- \\
         & \textsc{GenFirst} 600k & $0.5843$ & $0.1272$ & $0.1857$ & \textbf{0/3} \\
        \bottomrule
      \end{tabular*}
\end{table}

\section{Related Work}
\label{sec:related}

\paragraph{Latent space design and diffusability.}
Scaling diffusion transformers \cite{rombach2022high,peebles2023scalable,ma2024sit,esser2024scaling} with high-compression autoencoders \cite{chen2025dcae} has motivated shaping frozen latents via semantic alignment (\textsc{REPA}, \citealt{yu2025representation}; \textsc{VA-VAE}, \citealt{yao2025reconstruction}; \textsc{iREPA}, \citealt{singh2025irepa}) or frequency shaping \cite{skorokhodov2025improving,liu2025ssvae,ning2026spectrum}. \citet{zhong2026viv} show that $(\pi/2)\sum_i\sqrt{\lambda_i}$ correlates strongly with gFID across frozen tokenizers; we prove that this quantity is the Gaussian flow-matching risk and inverts under encoder optimization \cite{geirhos2020shortcut}.

\paragraph{Joint autoencoder--generator training.}
Naive denoising gradients collapse encoder variance, motivating stop-gradient alignment in \textsc{REPA-E} \cite{leng2025repae}. Subsequent joint methods stabilize training via target shrinkage and warmup (\textsc{DSD}, \citealt{wang2025dsd}; \textsc{LDLM}, \citealt{meshchaninov2026ldlm}), pixel-space Tweedie losses (\textsc{SpeeDiff}, \citealt{zhang2026speediff}), prior-noise tying (\textsc{Unified Latents}, \citealt{heek2026unified}), prior alignment (\textsc{PAE}, \citealt{yue2026pae}), or entropy plus DINOv2 alignment (\textsc{GenFirst}, \citealt{zheng2026genfirst}). Instead of proposing another training recipe, we quantify how much of the collapse is reversible coordinate distortion and show why channel and spatial regularizers must be combined.

\paragraph{Coordinate conditioning and dimensional collapse.}
Channel collapse under joint feedback parallels dimensional collapse in self-supervised learning \cite{roy2007effective,jing2022understanding}, coupled here to a nonlinear decoder. Preconditioning \cite{karras2022elucidating,karras2024analyzing,gerdes2024gud,fu2026jlt} and linear transforms on \emph{healthy} latents \cite{ahamed2026preconditioned,zhu2026morae,jeong2026rbldc,xu2026lldm} study well-conditioned encoders; we use exact bijections as a counterfactual probe across encoders degraded by controlled feedback and establish why anisotropic spectra outperform whitening.

\section{Conclusion}
\label{sec:conclusion}

Passing flow-matching gradients into an autoencoder creates a Schur-concave incentive to collapse minor channel eigenvalues, and when channel covariance is fixed, to suppress spatial high frequencies. Across Imagenette and 400k-step ImageNet-1k audits, exact linear recoloring of the frozen degraded VAE removes $50.5\%$--$81.6\%$ of DINOv2-L harm on ImageNet-1k and $\sim 60\%$ across Imagenette VAEs without altering reconstruction or mutual information. These findings have three practical implications. First, checkpoint selection under joint training cannot rely on flow loss or static spectral proxies, which invert as the encoder drifts; normalized tail variance $\tilde{\lambda}_{\min}$ (onset near $\Delta_0\approx0.8$ decades) and spatial high-frequency share directly track both shortcut modes. Second, for post-hoc repair of an already degraded encoder, recoloring latents to the pretrained anisotropic spectrum ($\mathcal{O}$) recovers $\sim 60\%$ of the quality loss without VAE retraining or a stop-gradient reference run, consistently outperforming whitening ($\mathcal{W}$). Third, preventing collapse under open diffusion gradients requires constraining channel and spatial structure jointly, pairing channel entropy or noise floors \cite{heek2026unified,zheng2026genfirst} with dense spatial alignment \cite{leng2025repae,singh2025irepa} or pixel-space losses \cite{zhang2026speediff}.

\paragraph{Limitations.}
Our risk and error-allocation results are exact for Gaussian latents and first-order in decoder sensitivity. Empirically, our controlled trainings use SiT-B/2 and $15.7\text{M}$ U-Net generators, evaluate primarily with DINOv2 and Inception distances, and run unguided on ImageNet-1k (with guidance sweeps up to $\text{CFG}=3.0$ on Imagenette). Finally, linear channel recoloring leaves $U$ as an upper bound combining information loss, spatial smoothing, and nonlinear coordinate warping; separating those terms requires nonlinear invertible probes.

\clearpage
\section*{Impact Statement}
This paper studies representation geometry and optimization dynamics in end-to-end latent generative models. Clarifying how generative feedback can lower training loss while degrading sample quality, and how invertible coordinate probes diagnose degraded autoencoders without retraining, may help researchers design and audit latent generative models more reliably. There are many potential societal consequences of advancing generative modeling, none of which we feel must be specifically highlighted here.

\section*{AI Use Statement}
In accordance with the ICML 2027 Generative AI Policy, we disclose that large language model (LLM) assistants were used to assist with experiment-dispatch automation scripts, summary aggregation scripts, literature cross-checking, figure-plotting scripts in Matplotlib, and manuscript editing. All experimental designs, mathematical derivations and proofs, numerical values, and bibliographic citations were verified directly against primary experimental logs, source code, and published references, and the authors take full responsibility for the entire contents of this paper.


\newpage
\appendix
\onecolumn

\section{Mathematical Proofs and Theoretical Details}
\label{app:proofs}

\subsection{Proof of Proposition~\ref{prop:schur} (Exact Gaussian Flow Risk and Strict Schur-Concavity)}

\begin{proof}
Let $z \sim \mathcal{N}(0, \Sigma_z)$ on $\mathbb{R}^C$ (representing a single spatial token of the latent field) with eigendecomposition $\Sigma_z = V \Lambda V^\top$, $\Lambda = \operatorname{diag}(\lambda_1,\dots,\lambda_C)$, and let $\varepsilon \sim \mathcal{N}(0, I_C)$ be independent of $z$. By orthogonal invariance of $\varepsilon$ and the squared Euclidean norm, rotating into principal coordinates $\bar{z} = V^\top z \sim \mathcal{N}(0, \Lambda)$ and $\bar{\varepsilon} = V^\top \varepsilon \sim \mathcal{N}(0, I_C)$ decouples the linear flow-matching interpolant $\bar{z}_t = (1-t)\bar{z} + t\bar{\varepsilon}$ into $C$ independent scalar Gaussian channels.

For channel $i$ at fixed $t \in (0,1)$, $(\bar{z}_{t,i}, \bar{v}_i)$ with target velocity $\bar{v}_i = \bar{\varepsilon}_i - \bar{z}_i$ are jointly zero-mean Gaussian with moments
\begin{equation}
  \operatorname{Var}(\bar{z}_{t,i}) = (1-t)^2 \lambda_i + t^2, \qquad
  \operatorname{Var}(\bar{v}_i) = \lambda_i + 1, \qquad
  \operatorname{Cov}(\bar{v}_i, \bar{z}_{t,i}) = t - (1-t)\lambda_i.
\end{equation}
The Bayes-optimal velocity predictor $\mathbb{E}[\bar{v}_i \mid \bar{z}_t, t] = \mathbb{E}[\bar{v}_i \mid \bar{z}_{t,i}, t]$ achieves minimum conditional mean-squared error
\begin{equation}
  \operatorname{Var}(\bar{v}_i \mid \bar{z}_{t,i}) \;=\; (\lambda_i + 1) - \frac{\big(t - (1-t)\lambda_i\big)^2}{(1-t)^2 \lambda_i + t^2}
  \;=\; \frac{\lambda_i \big[(1-t)^2 + t^2 + 2t(1-t)\big]}{(1-t)^2 \lambda_i + t^2}
  \;=\; \frac{\lambda_i}{(1-t)^2 \lambda_i + t^2},
\end{equation}
using $(1-t)^2 + t^2 + 2t(1-t) = ((1-t)+t)^2 = 1$. Integrating over $t \sim \mathcal{U}[0,1]$ for $\lambda_i > 0$ by completing the square $(1-t)^2 \lambda_i + t^2 = (\lambda_i + 1)\big[(t - \frac{\lambda_i}{\lambda_i+1})^2 + \frac{\lambda_i}{(\lambda_i+1)^2}\big]$ and substituting $t - \frac{\lambda_i}{\lambda_i+1} = \frac{\sqrt{\lambda_i}}{\lambda_i+1} \tan \theta$ gives
\begin{equation}
  g(\lambda_i) \;=\; \int_0^1 \frac{\lambda_i}{(1-t)^2 \lambda_i + t^2}\,dt
  \;=\; \sqrt{\lambda_i} \Big[\arctan\!\Big(\frac{1}{\sqrt{\lambda_i}}\Big) - \arctan\big({-\sqrt{\lambda_i}}\big)\Big]
  \;=\; \frac{\pi}{2}\sqrt{\lambda_i},
\end{equation}
since $\arctan(x) + \arctan(1/x) = \pi/2$ for all $x > 0$; continuity extends $g(0) = 0$. Summing over $i = 1,\dots,C$ yields $\mathcal{R}_{\mathrm{FM}}(\lambda) = \frac{\pi}{2}\sum_{i=1}^C \sqrt{\lambda_i}$, agreeing with the univariate coupling integral noted by \citet{kim2026quantile}.

Because $g$ is symmetric across coordinates and strictly concave on $(0,\infty)$ ($g''(s) = -\frac{\pi}{8} s^{-3/2} < 0$), the Schur--Ostrowski theorem \cite{marshall2011inequalities} implies that $\mathcal{R}_{\mathrm{FM}}(\lambda) = \sum_{i=1}^C g(\lambda_i)$ is strictly Schur-concave on $\mathbb{R}_{\ge 0}^C$. On $\Delta_\tau = \{\lambda \ge 0 : \sum_{i=1}^C \lambda_i = \tau\}$, every $\lambda \in \Delta_\tau$ majorizes isotropy $\lambda_{\mathrm{iso}} = (\tau/C)\mathbf{1}_C$ and is majorized by rank-1 collapse $\lambda_{\mathrm{rank1}} = (\tau,0,\dots,0)$, yielding the unique global maximum $\frac{\pi}{2}\sqrt{C\tau}$ at isotropy and unique global minimum $\frac{\pi}{2}\sqrt{\tau}$ (up to coordinate permutation) at rank-1 collapse. Finally, for any non-Gaussian zero-mean random vector $z$ with covariance $\Sigma_z$, restricting $v(z_t, t)$ to affine functions in $z_t$ at each $t$ achieves MSE $\mathcal{R}_{\mathrm{FM}}(\lambda)$, which upper-bounds the unrestricted Bayes risk $\inf_{v} \mathbb{E}[\|v(z_t,t) - (\varepsilon - z)\|_2^2]$.
\end{proof}

\subsection{Proof of Proposition~\ref{prop:metastable} (Metastable Collapse Gap Under Reconstruction Regularization)}

\begin{proof}
Let $f_\beta(s) = \frac{\pi}{2}\sqrt{s} + \beta(1+s)^{-1}$ for $s \ge 0$, so $F_\beta(s) = \sum_{i=1}^C f_\beta(s_i)$ on $\Delta_C = \{s \ge 0 : \sum_{i=1}^C s_i = C\}$.

\emph{Local threshold at isotropy $s_{\mathrm{iso}} = \mathbf{1}_C$.} For $s > 0$, $f_\beta'(s) = \frac{\pi}{4}s^{-1/2} - \beta(1+s)^{-2}$ and $f_\beta''(s) = -\frac{\pi}{8}s^{-3/2} + 2\beta(1+s)^{-3}$. At $s = 1$, $f_\beta''(1) = -\frac{\pi}{8} + \frac{\beta}{4}$. Because $s_{\mathrm{iso}}$ lies in the relative interior of $\Delta_C$ and $\nabla F_\beta(\mathbf{1}_C) = f_\beta'(1)\mathbf{1}_C$ is orthogonal to the trace-zero tangent subspace $T_{\mathbf{1}}\Delta_C = \{u \in \mathbb{R}^C : \mathbf{1}_C^\top u = 0\}$, the constrained quadratic form is $u^\top \nabla^2 F_\beta(\mathbf{1}_C) u = \big({-}\frac{\pi}{8} + \frac{\beta}{4}\big)\|u\|_2^2$ for all $u \in T_{\mathbf{1}}\Delta_C$. Hence $s_{\mathrm{iso}}$ is a strict local minimum for $\beta > \beta^* = \pi/2$ and locally unstable along every trace-preserving perturbation for $\beta < \pi/2$.

\emph{Global comparison against rank-1 collapse.} Evaluating $F_\beta$ at $s_{\mathrm{iso}} = (1,\dots,1)$ and $s_{\mathrm{rank1}} = (C,0,\dots,0)$ gives
\begin{equation}
  F_\beta(s_{\mathrm{iso}}) \;=\; C\Big(\frac{\pi}{2} + \frac{\beta}{2}\Big), \qquad
  F_\beta(s_{\mathrm{rank1}}) \;=\; \frac{\pi}{2}\sqrt{C} + \beta\Big(\frac{1}{C+1} + C - 1\Big).
\end{equation}
Subtracting the two expressions yields
\begin{equation}
  F_\beta(s_{\mathrm{iso}}) - F_\beta(s_{\mathrm{rank1}})
  \;=\; \frac{\pi}{2}\big(C - \sqrt{C}\big) - \beta\Big(C - 1 + \frac{1}{C+1} - \frac{C}{2}\Big)
  \;=\; \frac{\pi}{2}\sqrt{C}\big(\sqrt{C} - 1\big) - \beta\,\frac{C(C-1)}{2(C+1)}.
\end{equation}
Factoring $C - 1 = (\sqrt{C}-1)(\sqrt{C}+1)$ for $C \ge 2$, we obtain $F_\beta(s_{\mathrm{rank1}}) < F_\beta(s_{\mathrm{iso}})$ if and only if
\begin{equation}
  \beta \;<\; \frac{\frac{\pi}{2}\sqrt{C}(\sqrt{C}-1)}{\frac{C(\sqrt{C}-1)(\sqrt{C}+1)}{2(C+1)}}
  \;=\; \pi\,\frac{C+1}{\sqrt{C}(\sqrt{C}+1)} \;\eqqcolon\; \beta_{\mathrm{cross}}(C).
\end{equation}
Finally, $\beta_{\mathrm{cross}}(C) - \frac{\pi}{2} = \frac{\pi}{2}\cdot\frac{(\sqrt{C} - 1/2)^2 + 7/4}{C + \sqrt{C}} > 0$ for all $C > 0$, with $\beta_{\mathrm{cross}}(16) = \frac{17\pi}{20} = 1.70\beta^*$.
\end{proof}

\subsection{Proof of Proposition~\ref{prop:duality} (Decoded Error Allocation)}
\label{app:error_alloc}

\begin{proof}
Let $\tilde{z} = \Lambda'^{1/2}\Lambda^{-1/2}V^\top(z - m)$ map native latent $z$ (with covariance $\Sigma = V\Lambda V^\top$, $\operatorname{tr}(\Lambda) = \tau$) to generator coordinates of target spectrum $\lambda'_1,\dots,\lambda'_C > 0$ constrained to $\sum_{i=1}^C \lambda'_i = C$. If the learned sampler produces $\hat{\tilde{z}} = \tilde{z} + \delta\tilde{z}$ with uncorrelated principal-axis error variances $\mathbb{E}[\delta\tilde{z}_i^2] = e_i = c\,(\lambda'_i)^\gamma$ ($\gamma \in [0,1)$), then applying $T^{-1}$ yields native-space latent perturbation $\delta z = V \Lambda^{1/2}\Lambda'^{-1/2}\delta\tilde{z}$ with principal-axis variance $\frac{\lambda_i}{\lambda'_i} e_i = c\,\lambda_i (\lambda'_i)^{\gamma - 1}$. A first-order Taylor expansion of feature extractor $f \circ D_\phi$ around $z$ gives expected squared perceptual error
\begin{equation}
  \mathbb{E}\big[\|(f \circ D_\phi)(z + \delta z) - (f \circ D_\phi)(z)\|_2^2\big] \;\approx\; c \sum_{i=1}^{C} J_i\,\lambda_i\,(\lambda'_i)^{\gamma - 1} \;=\; \Phi_\gamma(\lambda'),
\end{equation}
where $J_i = \mathbb{E}[\|\partial (f \circ D_\phi)(z)/\partial v_i\|_2^2]$ along eigenvector $v_i$. Because $\gamma - 1 < 0$, each summand is strictly convex in $\lambda'_i > 0$. Introducing Lagrange multiplier $\nu > 0$ for $\sum_{i=1}^C \lambda'_i = C$, stationarity $(1-\gamma)c J_i \lambda_i (\lambda'_i)^{\gamma - 2} = \nu$ yields the unique global minimizer $\lambda'^\star_i \propto (J_i \lambda_i)^{1/(2-\gamma)}$. When $J_i \equiv J$ is uniform, $\lambda'^\star_i = C\,\lambda_i^{p^\star} / \sum_{j=1}^C \lambda_j^{p^\star}$ with $p^\star = \frac{1}{2-\gamma} \in [\frac{1}{2}, \frac{2}{3}]$ for $\gamma \in [0, \frac{1}{2}]$. Setting $\gamma = 0$ and $\lambda'_i(p) = C\,\lambda_i^p / S_p$ with $S_p = \sum_{j=1}^C \lambda_j^p$ gives $\Phi_0(\lambda'(p)) = \frac{c J}{C} S_p S_{1-p} = \Phi_0(\lambda'(1-p))$.
\end{proof}

\section{Experimental Controls, Decision Thresholds, and Attention-Precision Stability}
\label{app:protocol}

All counterfactual comparisons share fixed data orderings, noise streams, and stability thresholds chosen before evaluating the 400k-step endpoints:
\begin{itemize}
  \item \textbf{Exact pairing and posterior locking:} On ImageNet-1k, all five arms share pre-encoded posterior caches ($1{,}281{,}167$ training images $\times 2$ horizontal-flip orientations) verified by SHA-256 checksums, together with identical mini-batch index sequences and noise streams per seed $s \in \{1,2,3\}$. In \cref{eq:decomp}, recovery $R = \sum_{s=1}^3 G_s / \sum_{s=1}^3 H_s$ is evaluated whenever harm is reproducible ($H_s > 0$ on $3/3$ seeds and $\bar{H} \ge 2\,\mathrm{SD}(H)$), categorizing end-to-end harm as predominantly removable when $R \ge 50\%$ with $G_s > 0$ on $3/3$ seeds, negligible when $R < 20\%$, and partially removable otherwise.
  \item \textbf{Training-stability criterion and BF16 math-SDPA isolation:} Each $400\text{k}$-step ImageNet-1k run is partitioned into $400$ non-overlapping $1{,}000$-step windows and flagged unstable if any loss, gradient, or parameter becomes non-finite, if any post-$20\text{k}$ window exceeds $50\%$ gradient clipping (at global FP64 L2 threshold $1.0$), or if any post-$20\text{k}$ window's median loss exceeds $1.5\times$ the running minimum of prior window medians while its median pre-clip gradient norm exceeds $5\times$ the $(20\text{k}, 50\text{k}]$ baseline. As documented in \cref{tab:imagenet_health}, fused BF16 FlashAttention kernels suffered late-stage blowups on ill-conditioned $\alpha{=}1$ latents \cite{qiu2026flash,chen2026bf16}, whereas exact BF16 math SDPA achieves $15/15$ clean completions across the entire $400\text{k}$-step horizon.
\end{itemize}

\begin{table}[!ht]
  \caption{\textbf{Training stability on ImageNet-1k.} All three seeds per arm complete 400k steps under BF16 math SDPA. Rates and outcomes follow seed order 1, 2, 3. The worst window excludes the first 20k steps.}
  \label{tab:imagenet_health}
  \centering
  \small
      \begin{tabular}{lccc}
        \toprule
        Dose and chart & Overall clipping & Worst window & Fused Flash-BF16 outcome \\
        \midrule
        $(\alpha{=}0,\;\mathcal{P})$ & $0.14\%$ / $0.11\%$ / $0.21\%$ & $0.0\%$ / $0.0\%$ / $0.0\%$ & 3/3 Healthy ($\le 1.3\%$) \\
        $(\alpha{=}1,\;\mathcal{P})$ & $1.87\%$ / $2.19\%$ / $2.11\%$ & $7.7\%$ / $7.0\%$ / $6.8\%$ & Diverged at $168\text{k}$ / $207\text{k}$ / $156\text{k}$ \\
        $(\alpha{=}1,\;\mathcal{C})$ & $0.49\%$ / $0.60\%$ / $0.48\%$ & $1.1\%$ / $1.2\%$ / $1.4\%$ & Diverged at $295\text{k}$ / Healthy / $345\text{k}$ \\
        $(\alpha{=}0.10,\;\mathcal{P})$ & $0.24\%$ / $0.37\%$ / $0.26\%$ & $1.0\%$ / $1.3\%$ / $1.1\%$ & 3/3 Healthy ($\le 1.3\%$) \\
        $(\alpha{=}0.10,\;\mathcal{C})$ & $0.24\%$ / $0.28\%$ / $0.27\%$ & $0.1\%$ / $0.2\%$ / $0.1\%$ & 3/3 Healthy ($\le 1.3\%$) \\
        \bottomrule
      \end{tabular}
\end{table}

\FloatBarrier
\clearpage
\section{Per-Seed ImageNet-1k Endpoints and Training Trajectories}
\label{app:imagenet_seeds}

\cref{tab:imagenet_per_seed,tab:imagenet_traj} report all $15$ primary $50{,}000$-sample ImageNet-1k endpoints at $400\text{k}$ steps, the $9$ independent $100\text{k}$-checkpoint branch endpoints, and the $10{,}000$-sample trajectories from $100\text{k}$ to $400\text{k}$ steps ($60$ total evaluations).

\begin{table}[!ht]
  \caption{\textbf{ImageNet-1k endpoints at 400k steps.} We use 50k samples per run, SDE-250, CFG $1.0$ and EMA $0.9999$. The last three rows give the independent 100k branch in seed order 1, 2, 3. Their mean DINOv2-L distances are $768.03$, $1014.55$ and $893.03$, respectively.}
  \label{tab:imagenet_per_seed}
  \centering
  \small
      \resizebox{\textwidth}{!}{%
      \setlength{\tabcolsep}{2.7pt}
      \begin{tabular}{llcccccc}
        \toprule
        Cohort and arm & Seed & Loss & FID-50K $\downarrow$ & DINOv2-L $\downarrow$ & DINOv2-B $\downarrow$ & Recall $\uparrow$ & Coverage $\uparrow$ \\
        \midrule
        \multirow{3}{*}{Scratch $(0,\;\mathcal{P})$} & Seed 1 & $0.9288$ & $38.55$ & $772.24$ & $696.69$ & $0.2935$ & $0.0462$ \\
         & Seed 2 & $0.9294$ & $37.81$ & $762.38$ & $682.34$ & $0.2983$ & $0.0468$ \\
         & Seed 3 & $0.9277$ & $37.85$ & $764.17$ & $686.34$ & $0.2961$ & $0.0468$ \\
        \midrule
        \multirow{3}{*}{Scratch $(1,\;\mathcal{P})$} & Seed 1 & $0.1280$ & $67.19$ & $1004.96$ & $1010.84$ & $0.0954$ & $0.0287$ \\
         & Seed 2 & $0.1287$ & $69.03$ & $1021.79$ & $1031.05$ & $0.0843$ & $0.0285$ \\
         & Seed 3 & $0.1283$ & $68.47$ & $1019.48$ & $1029.14$ & $0.0886$ & $0.0281$ \\
        \midrule
        \multirow{3}{*}{Scratch $(1,\;\mathcal{C})$} & Seed 1 & $0.3472$ & $\mathbf{49.16}$ & $\mathbf{875.75}$ & $\mathbf{837.40}$ & $\mathbf{0.2162}$ & $\mathbf{0.0367}$ \\
         & Seed 2 & $0.3477$ & $\mathbf{50.68}$ & $\mathbf{888.62}$ & $\mathbf{853.78}$ & $\mathbf{0.2126}$ & $\mathbf{0.0356}$ \\
         & Seed 3 & $0.3470$ & $\mathbf{51.98}$ & $\mathbf{904.39}$ & $\mathbf{870.62}$ & $\mathbf{0.2014}$ & $\mathbf{0.0340}$ \\
        \midrule
        \multirow{3}{*}{Scratch $(0.10,\;\mathcal{P})$} & Seed 1 & $0.3756$ & $40.11$ & $787.24$ & $718.23$ & $0.2710$ & $0.0438$ \\
         & Seed 2 & $0.3753$ & $39.03$ & $776.87$ & $703.07$ & $0.2728$ & $0.0458$ \\
         & Seed 3 & $0.3752$ & $39.36$ & $777.84$ & $706.23$ & $0.2871$ & $0.0456$ \\
        \midrule
        \multirow{3}{*}{Scratch $(0.10,\;\mathcal{C})$} & Seed 1 & $0.6074$ & $\mathbf{38.07}$ & $\mathbf{769.32}$ & $\mathbf{696.10}$ & $\mathbf{0.3013}$ & $\mathbf{0.0453}$ \\
         & Seed 2 & $0.6081$ & $\mathbf{37.87}$ & $\mathbf{766.35}$ & $\mathbf{694.20}$ & $\mathbf{0.2852}$ & $0.0448$ \\
         & Seed 3 & $0.6072$ & $\mathbf{38.17}$ & $\mathbf{771.06}$ & $\mathbf{699.66}$ & $\mathbf{0.2893}$ & $0.0447$ \\
        \midrule
        Branch $(0,\;\mathcal{P})$ & 1 / 2 / 3 & $0.929$ & $38.76$ / $37.87$ / $38.11$ & $775.09$ / $763.43$ / $765.56$ & $698.27$ / $684.06$ / $686.87$ & $0.2890$ & $0.0467$ \\
        Branch $(1,\;\mathcal{P})$ & 1 / 2 / 3 & $0.128$ & $66.65$ / $69.13$ / $68.55$ & $1002.72$ / $1024.61$ / $1016.33$ & $1005.93$ / $1034.18$ / $1026.35$ & $0.0913$ & $0.0280$ \\
        Branch $(1,\;\mathcal{C})$ & 1 / 2 / 3 & $0.347$ & $\mathbf{49.60}$ / $\mathbf{51.11}$ / $\mathbf{51.90}$ & $\mathbf{880.28}$ / $\mathbf{894.71}$ / $\mathbf{904.08}$ & $\mathbf{842.28}$ / $\mathbf{861.50}$ / $\mathbf{871.62}$ & $\mathbf{0.2038}$ & $\mathbf{0.0357}$ \\
        \bottomrule
      \end{tabular}%
      }
\end{table}

\begin{table}[!ht]
  \caption{\textbf{ImageNet-1k trajectories in \cref{fig:imagenet}b.} DINOv2-L distance (10k samples, mean $\pm$ sample SD over three seeds).}
  \label{tab:imagenet_traj}
  \centering
  \small
      \begin{tabular*}{\textwidth}{@{\extracolsep{\fill}}lccccc@{}}
        \toprule
        Dose and chart & 100k & 200k & 300k & 400k & Best step \\
        \midrule
        $(\alpha{=}0,\;\mathcal{P})$ & $1046.15 \pm 2.61$ & $913.14 \pm 1.97$ & $839.12 \pm 5.08$ & $\mathbf{793.25 \pm 7.29}$ & $400\text{k}$ \\
        $(\alpha{=}0.10,\;\mathcal{C})$ & $1062.91 \pm 6.54$ & $924.72 \pm 3.66$ & $845.85 \pm 6.07$ & $\mathbf{797.58 \pm 2.45}$ & $400\text{k}$ \\
        $(\alpha{=}0.10,\;\mathcal{P})$ & $1067.11 \pm 4.28$ & $935.92 \pm 3.86$ & $859.65 \pm 4.75$ & $\mathbf{807.63 \pm 6.99}$ & $400\text{k}$ \\
        $(\alpha{=}1,\;\mathcal{C})$ & $1147.78 \pm 11.94$ & $1026.57 \pm 8.96$ & $964.66 \pm 16.37$ & $\mathbf{918.68 \pm 12.55}$ & $400\text{k}$ \\
        $(\alpha{=}1,\;\mathcal{P})$ & $1288.07 \pm 9.08$ & $1149.68 \pm 8.26$ & $1082.70 \pm 8.31$ & $\mathbf{1039.89 \pm 9.94}$ & $400\text{k}$ \\
        \bottomrule
      \end{tabular*}
\end{table}

\section{Per-Seed Factorial Results and Public VAE Spectra}
\label{app:part2_seeds}
\label{app:public_full}

\cref{tab:part2_per_seed} reports paired per-seed differences across all $48$ runs ($4\text{ cells} \times 4\text{ charts} \times 3\text{ seeds}$) of the $2\times 2$ backbone-by-objective experiment on Imagenette; in the reference \texttt{SiT-B/2}$\times$\texttt{Flow Matching} cell, the factorial setup reproduces the \cref{tab:imagenette_cross} Imagenette endpoints ($1561.4 / 2023.6 / 1741.9 / 1790.7$ vs.\ $1564.7 / 2026.3 / 1744.5 / 1792.0$) within $0.21\%$ on every arm. \cref{tab:public_corr} reports both raw posterior covariance $\Sigma_z$ and standardized correlation spectra (alongside posterior noise variance shares) for all six public checkpoints; mean-only $\operatorname{Cov}(\mu)$ eigenvalues agree with $\Sigma_z$ within $<2\%$.

\begin{table}[!ht]
  \caption{\textbf{Paired differences for the four settings in \cref{fig:2x2}.} Triples follow seed order 1, 2, 3.}
  \label{tab:part2_per_seed}
  \centering
  \small
      \resizebox{\textwidth}{!}{%
      \setlength{\tabcolsep}{4pt}
      \begin{tabular}{lcccc}
        \toprule
        Backbone and objective & $H_s$ (DINOv2-L) & $G_{\mathcal C,s}$ (DINOv2-L) & $\mathcal W-\mathcal C$ (DINOv2-L) & $\mathcal W-\mathcal C$ (FID) \\
        \midrule
        \texttt{SiT-B/2} $\times$ Flow Matching & $+460.50$ / $+444.42$ / $+481.67$ & $+277.64$ / $+277.37$ / $+289.99$ & $+60.80$ / $+52.97$ / $+32.65$ & $+15.63$ / $+12.22$ / $+12.03$ \\
        \texttt{U-Net} $\times$ Flow Matching & $+344.35$ / $+358.06$ / $+365.12$ & $+161.81$ / $+169.08$ / $+159.40$ & $-5.34$ / $+13.66$ / $-8.75$ & $+4.62$ / $+6.52$ / $+5.99$ \\
        \texttt{SiT-B/2} $\times$ VP-DDPM & $+183.07$ / $+135.80$ / $+134.22$ & $+94.35$ / $+83.42$ / $+84.27$ & $+59.49$ / $+71.91$ / $+77.68$ & $+9.83$ / $+12.56$ / $+12.86$ \\
        \texttt{U-Net} $\times$ VP-DDPM & $-338.20$ / $-231.16$ / $-470.37$ & $-344.53$ / $-314.93$ / $-652.87$ & $+57.47$ / $+133.70$ / $+99.04$ & $+6.97$ / $+4.49$ / $+1.47$ \\
        \bottomrule
      \end{tabular}%
      }
\end{table}

\begin{table}[!ht]
  \caption{\textbf{Covariance and correlation spectra of public VAEs} ($9{,}469$ Imagenette training images, $256\times 256$).}
  \label{tab:public_corr}
  \centering
  \small
      \begin{tabular*}{\textwidth}{@{\extracolsep{\fill}}llccccc@{}}
        \toprule
        Architecture & Public Checkpoint & Matrix View & Eff.\ Rank / $C$ & $\tilde{\lambda}_{\min}$ & Top-Mode Share & Noise Fraction \\
        \midrule
        \multirow{6}{*}{\texttt{f8d4} (4-ch)} & \multirow{2}{*}{Initial (\texttt{REPA-E/sdvae})} & Covariance & $0.8578$ & $0.5017$ & $0.4896$ & $6.63 \times 10^{-8}$ \\
         & & Correlation & $0.8949$ & $0.4581$ & $0.4343$ & --- \\
         & \multirow{2}{*}{\textsc{REPA-E} 400k (stop-grad)} & Covariance & $0.9714$ & $0.7388$ & $0.3438$ & $1.13 \times 10^{-3}$ \\
         & & Correlation & $0.9734$ & $0.7162$ & $0.3356$ & --- \\
         & \multirow{2}{*}{\textsc{GenFirst} 600k (diff-grad)} & Covariance & $0.9062$ & $0.5420$ & $0.4422$ & $2.10 \times 10^{-3}$ \\
         & & Correlation & $0.9175$ & $0.5874$ & $0.4309$ & --- \\
        \midrule
        \multirow{6}{*}{\texttt{f16d32} (32-ch)} & \multirow{2}{*}{Initial (\texttt{REPA-E/vavae})} & Covariance & $0.6997$ & $0.0344$ & $0.1044$ & $3.81 \times 10^{-10}$ \\
         & & Correlation & $0.7188$ & $0.0374$ & $0.0941$ & --- \\
         & \multirow{2}{*}{\textsc{REPA-E} 400k (stop-grad)} & Covariance & $0.6660$ & $0.1667$ & $0.1505$ & $3.98 \times 10^{-3}$ \\
         & & Correlation & $0.6635$ & $0.1688$ & $0.1542$ & --- \\
         & \multirow{2}{*}{\textsc{GenFirst} 600k (frozen-dec.)} & Covariance & $0.5843$ & $0.1272$ & $0.1857$ & $1.66 \times 10^{-2}$ \\
         & & Correlation & $0.5886$ & $0.1272$ & $0.1864$ & --- \\
        \bottomrule
      \end{tabular*}
\end{table}

\FloatBarrier
\section{Ablations on In-Training Constraints and Post-Hoc Patches}
\label{app:diagnostics}

To clarify why generator training in recolored input coordinates ($\mathcal{C}$ or $\mathcal{O}$) is needed, and why 1D encoder penalties or training-free post-hoc patches do not resolve end-to-end degradation, we summarize four ablation experiments on Imagenette ($256\times 256$, 16-channel Z-Image VAE):
\begin{itemize}
  \item \textbf{Scalar 1D spectral regularizers during joint training:} Augmented Lagrangian penalties on channel $\log\det \Sigma_z$ or excess-capacity lower bounds restore posterior effective rank from $1.31$ (unconstrained joint training) to $9.98$--$9.99$, but worsen pixel reconstruction L1 ($0.052 \to 0.062$) and 20k-step SiT-B/2 FID ($236.4 \to 263.3$--$265.3$). With a differentiable batch-level covariance bridge, channel drift stays below $3\times10^{-8}$ and channel Gaussian risk remains at its initial value, while spatial Gaussian risk falls to $0.52$ of its initial value ($0.9611\to0.5003$). At 5k steps, anchoring and whitening reduce the high-frequency share by $31.8$ and $32.4$ percentage points relative to the stop-gradient control (\cref{fig:residual_public}a).
  \item \textbf{Posterior noise floors:} Injecting fixed relative posterior noise $\sigma = 0.05$ into a frozen decoder degrades rFID and LPIPS by $1.87\times$ and $1.72\times$, whereas learnable or unnormalized posterior noise lets the encoder inflate latent signal norms and shrink the effective noise-to-signal ratio to $4.3 \times 10^{-5}$ of its initial value.
  \item \textbf{Training-free sampler, optimal-transport, and decoder patches:} Upgrading ODE integration from Euler-50 to Heun-250 or adaptive Dopri5 lowers terminal Gaussian KL mismatch on concentrated ($p=3$) latents from $2917.2$ to $550.2$, yet generated DINOv2-L FD worsens by $+144.7$. Transplanting empirical second-order covariance errors onto ground-truth latents raises decoded DINOv2-L from $26.2$ to $100.7$, confirming a second-order penalty that accounts for only a small fraction of the full generated distance ($2593.3$). Retraining the decoder on frozen degraded latents or applying post-hoc optimal-transport re-coupling likewise fails to recover generation quality.
  \item \textbf{Input-coordinate conditioning vs.\ loss-metric reweighting:} Decoupling generator input coordinates from the quadratic loss metric in a $2\times 2$ swap (holding native vs.\ concentrated $p=3$ inputs fixed while applying inverse-variance weighting inside $\mathcal{L}_{\mathrm{FM}}$) worsens DINOv2-L by $+45.3$ and $+335.6$ points, even when normalized loss weights reduce gradient clipping from $100\%$ to $0.27\%$. Transformer generators therefore require well-conditioned \emph{input} coordinates rather than reweighted loss gradients.
\end{itemize}


\begin{thebibliography}{43}
\providecommand{\natexlab}[1]{#1}
\providecommand{\url}[1]{\texttt{#1}}
\expandafter\ifx\csname urlstyle\endcsname\relax
  \providecommand{\doi}[1]{doi: #1}\else
  \providecommand{\doi}{doi: \begingroup \urlstyle{rm}\Url}\fi

\bibitem[Ahamed et~al.(2026)Ahamed, Gal, Siddiqui, Ghyselincks, Eliasof, and
  Haber]{ahamed2026preconditioned}
Ahamed, S., Gal, E., Siddiqui, M. S.~R., Ghyselincks, S., Eliasof, M., and
  Haber, E.
\newblock Preconditioned flow matching.
\newblock \emph{arXiv preprint arXiv:2603.02337}, 2026.

\bibitem[Albergo \& Vanden-Eijnden(2023)Albergo and
  Vanden-Eijnden]{albergo2023building}
Albergo, M.~S. and Vanden-Eijnden, E.
\newblock Building normalizing flows with stochastic interpolants.
\newblock In \emph{International Conference on Learning Representations
  (ICLR)}, 2023.

\bibitem[Chen et~al.(2025)Chen, Cai, Chen, Zeiler, and Han]{chen2025dcae}
Chen, J., Cai, H., Chen, J., Zeiler, M., and Han, S.
\newblock Deep compression autoencoder for efficient high-resolution diffusion
  models.
\newblock In \emph{International Conference on Learning Representations
  (ICLR)}, 2025.

\bibitem[Chen et~al.(2026)Chen, Dong, Di, Jia, Wu, Xie, Zheng, Li, Chen, Wang,
  Xing, and Wang]{chen2026bf16}
Chen, J., Dong, D., Di, H., Jia, H., Wu, J., Xie, H., Zheng, M., Li, Y., Chen,
  L., Wang, H., Xing, E.~P., and Wang, H.
\newblock Broken symmetry in {BF16} attention: Why {FlashAttention} gradients
  blow up late in training.
\newblock \emph{arXiv preprint arXiv:2609.34272}, 2026.

\bibitem[Esser et~al.(2024)Esser, Kulal, Blattmann, Entezari, M{\"u}ller,
  Saini, Levi, Lorenz, Sauer, Boesel, Podell, Dockhorn, English, Lacey,
  Goodwin, Marek, and Rombach]{esser2024scaling}
Esser, P., Kulal, S., Blattmann, A., Entezari, R., M{\"u}ller, J., Saini, H.,
  Levi, Y., Lorenz, D., Sauer, A., Boesel, F., Podell, D., Dockhorn, T.,
  English, Z., Lacey, K., Goodwin, A., Marek, Y., and Rombach, R.
\newblock Scaling rectified flow transformers for high-resolution image
  synthesis.
\newblock In \emph{Proceedings of the 41st International Conference on Machine
  Learning (ICML)}, volume 235, pp.\  12606--12633, 2024.

\bibitem[Fu et~al.(2026)Fu, Wang, Zhou, Cen, and Zhu]{fu2026jlt}
Fu, F., Wang, T., Zhou, G., Cen, J., and Zhu, Q.
\newblock Equivalent flows, unequal learning: Clean-latent prediction in
  transformers.
\newblock \emph{arXiv preprint arXiv:2605.27102}, 2026.

\bibitem[Geirhos et~al.(2020)Geirhos, Jacobsen, Michaelis, Zemel, Brendel,
  Bethge, and Wichmann]{geirhos2020shortcut}
Geirhos, R., Jacobsen, J.-H., Michaelis, C., Zemel, R., Brendel, W., Bethge,
  M., and Wichmann, F.~A.
\newblock Shortcut learning in deep neural networks.
\newblock \emph{Nature Machine Intelligence}, 2\penalty0 (11):\penalty0
  665--673, 2020.

\bibitem[Gerdes et~al.(2024)Gerdes, Welling, and Cheng]{gerdes2024gud}
Gerdes, M., Welling, M., and Cheng, M. C.~N.
\newblock {GUD}: Generation with unified diffusion.
\newblock \emph{arXiv preprint arXiv:2410.02667}, 2024.

\bibitem[Heek et~al.(2026)Heek, Hoogeboom, Mensink, and
  Salimans]{heek2026unified}
Heek, J., Hoogeboom, E., Mensink, T., and Salimans, T.
\newblock Unified latents ({UL}): How to train your latents.
\newblock \emph{arXiv preprint arXiv:2602.17270}, 2026.

\bibitem[Heusel et~al.(2017)Heusel, Ramsauer, Unterthiner, Nessler, and
  Hochreiter]{heusel2017gans}
Heusel, M., Ramsauer, H., Unterthiner, T., Nessler, B., and Hochreiter, S.
\newblock {GANs} trained by a two time-scale update rule converge to a local
  {N}ash equilibrium.
\newblock In \emph{Advances in Neural Information Processing Systems
  (NeurIPS)}, volume~30, pp.\  6626--6637, 2017.

\bibitem[Ho et~al.(2020)Ho, Jain, and Abbeel]{ho2020denoising}
Ho, J., Jain, A., and Abbeel, P.
\newblock Denoising diffusion probabilistic models.
\newblock In \emph{Advances in Neural Information Processing Systems
  (NeurIPS)}, volume~33, pp.\  6840--6851, 2020.

\bibitem[Jeong et~al.(2026)Jeong, Jeon, and Kim]{jeong2026rbldc}
Jeong, H., Jeon, J., and Kim, Y.-S.
\newblock {RB-LDC}: Redundancy-balanced latent coding for noise-robust
  diffusion latents.
\newblock \emph{arXiv preprint arXiv:2611.13955}, 2026.

\bibitem[Jing et~al.(2022)Jing, Vincent, LeCun, and
  Tian]{jing2022understanding}
Jing, L., Vincent, P., LeCun, Y., and Tian, Y.
\newblock Understanding dimensional collapse in contrastive self-supervised
  learning.
\newblock In \emph{International Conference on Learning Representations
  (ICLR)}, 2022.

\bibitem[Karras et~al.(2022)Karras, Aittala, Aila, and
  Laine]{karras2022elucidating}
Karras, T., Aittala, M., Aila, T., and Laine, S.
\newblock Elucidating the design space of diffusion-based generative models.
\newblock In \emph{Advances in Neural Information Processing Systems
  (NeurIPS)}, volume~35, pp.\  26565--26577, 2022.

\bibitem[Karras et~al.(2024)Karras, Aittala, Lehtinen, Hellsten, Aila, and
  Laine]{karras2024analyzing}
Karras, T., Aittala, M., Lehtinen, J., Hellsten, J., Aila, T., and Laine, S.
\newblock Analyzing and improving the training dynamics of diffusion models.
\newblock In \emph{Proceedings of the IEEE/CVF Conference on Computer Vision
  and Pattern Recognition (CVPR)}, pp.\  24174--24184, 2024.

\bibitem[Kim et~al.(2026)Kim, Cho, and Kim]{kim2026quantile}
Kim, J.-Y., Cho, S.-Y., and Kim, H.-G.
\newblock One-sided quantile coupling for flow matching.
\newblock \emph{arXiv preprint arXiv:2608.00978}, 2026.

\bibitem[Kingma \& Welling(2014)Kingma and Welling]{kingma2014auto}
Kingma, D.~P. and Welling, M.
\newblock Auto-encoding variational {B}ayes.
\newblock In \emph{International Conference on Learning Representations
  (ICLR)}, 2014.

\bibitem[Leng et~al.(2025)Leng, Singh, Hou, Xing, Xie, and
  Zheng]{leng2025repae}
Leng, X., Singh, J., Hou, Y., Xing, Z., Xie, S., and Zheng, L.
\newblock {REPA-E}: Unlocking {VAE} for end-to-end tuning with latent diffusion
  transformers.
\newblock In \emph{Proceedings of the IEEE/CVF International Conference on
  Computer Vision (ICCV)}, 2025.

\bibitem[Lipman et~al.(2023)Lipman, Chen, Ben-Hamu, Nickel, and
  Le]{lipman2023flow}
Lipman, Y., Chen, R. T.~Q., Ben-Hamu, H., Nickel, M., and Le, M.
\newblock Flow matching for generative modeling.
\newblock In \emph{International Conference on Learning Representations
  (ICLR)}, 2023.

\bibitem[Liu et~al.(2025)Liu, Deng, Yang, Teng, Gu, and Tang]{liu2025ssvae}
Liu, S., Deng, X., Yang, Z., Teng, J., Gu, X., and Tang, J.
\newblock Delving into latent spectral biasing of video {VAEs} for superior
  diffusability.
\newblock \emph{arXiv preprint arXiv:2512.05394}, 2025.

\bibitem[Liu et~al.(2023)Liu, Gong, and Liu]{liu2023flow}
Liu, X., Gong, C., and Liu, Q.
\newblock Flow straight and fast: Learning to generate and transfer data with
  rectified flow.
\newblock In \emph{International Conference on Learning Representations
  (ICLR)}, 2023.

\bibitem[Ma et~al.(2024)Ma, Goldstein, Albergo, Boffi, Vanden-Eijnden, and
  Xie]{ma2024sit}
Ma, N., Goldstein, M., Albergo, M.~S., Boffi, N.~M., Vanden-Eijnden, E., and
  Xie, S.
\newblock {SiT}: Exploring flow and diffusion-based generative models with
  scalable interpolant transformers.
\newblock In \emph{European Conference on Computer Vision (ECCV)}, pp.\
  23--40, 2024.

\bibitem[Marshall et~al.(2011)Marshall, Olkin, and
  Arnold]{marshall2011inequalities}
Marshall, A.~W., Olkin, I., and Arnold, B.~C.
\newblock \emph{Inequalities: Theory of Majorization and Its Applications}.
\newblock Springer, 2nd edition, 2011.

\bibitem[Meshchaninov et~al.(2026)Meshchaninov, Shabalin, Chimbulatov,
  Gushchin, Koziev, Korotin, and Vetrov]{meshchaninov2026ldlm}
Meshchaninov, V., Shabalin, A., Chimbulatov, E., Gushchin, N., Koziev, I.,
  Korotin, A., and Vetrov, D.
\newblock How to train your latent diffusion language model jointly with the
  latent space.
\newblock \emph{arXiv preprint arXiv:2605.07933}, 2026.

\bibitem[Naeem et~al.(2020)Naeem, Oh, Uh, Choi, and Yoo]{naeem2020reliable}
Naeem, M.~F., Oh, S.~J., Uh, Y., Choi, Y., and Yoo, J.
\newblock Reliable fidelity and diversity metrics for generative models.
\newblock In \emph{Proceedings of the 37th International Conference on Machine
  Learning (ICML)}, volume 119, pp.\  7176--7185, 2020.

\bibitem[Ning et~al.(2026)Ning, Li, Zhang, Liu, Blaschko, Salah, and
  Ertugrul]{ning2026spectrum}
Ning, M., Li, M., Zhang, L., Liu, L., Blaschko, M.~B., Salah, A.~A., and
  Ertugrul, I.~O.
\newblock Spectrum matching: A unified perspective for superior diffusability
  in latent diffusion.
\newblock \emph{arXiv preprint arXiv:2603.14645}, 2026.

\bibitem[Oquab et~al.(2024)Oquab, Darcet, Moutakanni, Vo, Szafraniec, Khalidov,
  Fernandez, Haziza, Massa, El-Nouby, et~al.]{oquab2024dinov2}
Oquab, M., Darcet, T., Moutakanni, T., Vo, H., Szafraniec, M., Khalidov, V.,
  Fernandez, P., Haziza, D., Massa, F., El-Nouby, A., et~al.
\newblock {DINOv2}: Learning robust visual features without supervision.
\newblock \emph{Transactions on Machine Learning Research (TMLR)}, 2024.

\bibitem[Peebles \& Xie(2023)Peebles and Xie]{peebles2023scalable}
Peebles, W. and Xie, S.
\newblock Scalable diffusion models with transformers.
\newblock In \emph{Proceedings of the IEEE/CVF International Conference on
  Computer Vision (ICCV)}, pp.\  4195--4205, 2023.

\bibitem[Qiu \& Yao(2026)Qiu and Yao]{qiu2026flash}
Qiu, H. and Yao, Q.
\newblock Why low-precision transformer training fails: An analysis on flash
  attention.
\newblock In \emph{International Conference on Learning Representations
  (ICLR)}, 2026.

\bibitem[Rombach et~al.(2022)Rombach, Blattmann, Lorenz, Esser, and
  Ommer]{rombach2022high}
Rombach, R., Blattmann, A., Lorenz, D., Esser, P., and Ommer, B.
\newblock High-resolution image synthesis with latent diffusion models.
\newblock In \emph{Proceedings of the IEEE/CVF Conference on Computer Vision
  and Pattern Recognition (CVPR)}, pp.\  10684--10695, 2022.

\bibitem[Roy \& Vetterli(2007)Roy and Vetterli]{roy2007effective}
Roy, O. and Vetterli, M.
\newblock The effective rank: A measure of effective dimensionality.
\newblock In \emph{Proceedings of the 15th European Signal Processing
  Conference (EUSIPCO)}, pp.\  606--610, 2007.

\bibitem[Singh et~al.(2025)Singh, Leng, Wu, Zheng, Zhang, Shechtman, and
  Xie]{singh2025irepa}
Singh, J., Leng, X., Wu, Z., Zheng, L., Zhang, R., Shechtman, E., and Xie, S.
\newblock What matters for representation alignment: Global information or
  spatial structure?
\newblock \emph{arXiv preprint arXiv:2512.10794}, 2025.

\bibitem[Skorokhodov et~al.(2025)Skorokhodov, Girish, Hu, Menapace, Li, Abdal,
  Tulyakov, and Siarohin]{skorokhodov2025improving}
Skorokhodov, I., Girish, S., Hu, B., Menapace, W., Li, Y., Abdal, R., Tulyakov,
  S., and Siarohin, A.
\newblock Improving the diffusability of autoencoders.
\newblock In \emph{Proceedings of the 42nd International Conference on Machine
  Learning (ICML)}, volume 267, 2025.

\bibitem[Song et~al.(2021)Song, Meng, and Ermon]{song2021denoising}
Song, J., Meng, C., and Ermon, S.
\newblock Denoising diffusion implicit models.
\newblock In \emph{International Conference on Learning Representations
  (ICLR)}, 2021.

\bibitem[Wang \& Zhang(2025)Wang and Zhang]{wang2025dsd}
Wang, X. and Zhang, M.
\newblock Diffusion as self-distillation: End-to-end latent diffusion in one
  model.
\newblock \emph{arXiv preprint arXiv:2511.14716}, 2025.

\bibitem[Xu et~al.(2026)Xu, Zhang, Hu, and Huang]{xu2026lldm}
Xu, T., Zhang, Y., Hu, J., and Huang, H.
\newblock Lossless latent diffusion models.
\newblock \emph{arXiv preprint arXiv:2611.25454}, 2026.

\bibitem[Yao et~al.(2025)Yao, Yang, and Wang]{yao2025reconstruction}
Yao, J., Yang, B., and Wang, X.
\newblock Reconstruction vs. generation: Taming optimization dilemma in latent
  diffusion models.
\newblock In \emph{Proceedings of the IEEE/CVF Conference on Computer Vision
  and Pattern Recognition (CVPR)}, 2025.

\bibitem[Yu et~al.(2025)Yu, Kwak, Jang, Jeong, Huang, Shin, and
  Xie]{yu2025representation}
Yu, S., Kwak, S., Jang, H., Jeong, J., Huang, J., Shin, J., and Xie, S.
\newblock Representation alignment for generation: Training diffusion
  transformers is easier than you think.
\newblock In \emph{International Conference on Learning Representations
  (ICLR)}, 2025.

\bibitem[Yue et~al.(2026)Yue, Hu, Chen, Zhang, Pan, Liu, Wang, Lan, Zhu, Zheng,
  and Wang]{yue2026pae}
Yue, Z., Hu, T., Chen, M., Zhang, H., Pan, Z., Liu, T., Wang, Z., Lan, J., Zhu,
  X., Zheng, B., and Wang, Y.
\newblock What matters for diffusion-friendly latent manifold? prior-aligned
  autoencoders for latent diffusion.
\newblock \emph{arXiv preprint arXiv:2605.07915}, 2026.

\bibitem[Zhang et~al.(2026)Zhang, Chu, Li, Yang, Yue, Bouman, Song, and
  Guo]{zhang2026speediff}
Zhang, B., Chu, W., Li, Y., Yang, L., Yue, Y., Bouman, K.~L., Song, Y., and
  Guo, Q.
\newblock {SpeeDiff}: Scalable pixel-anchored end-to-end latent diffusion
  model.
\newblock In \emph{Proceedings of the IEEE/CVF Conference on Computer Vision
  and Pattern Recognition (CVPR)}, 2026.

\bibitem[Zheng et~al.(2026)Zheng, Zhang, Yang, Chen, Zhu, Deng, and
  Zhang]{zheng2026genfirst}
Zheng, G., Zhang, Y., Yang, T., Chen, Y., Zhu, R., Deng, J., and Zhang, Y.
\newblock {GenFirst}: Generation before reconstruction for stable end-to-end
  latent generative modeling.
\newblock \emph{arXiv preprint arXiv:2608.29335}, 2026.

\bibitem[Zhong et~al.(2026)Zhong, Tian, Wang, Tao, and Wan]{zhong2026viv}
Zhong, T., Tian, X., Wang, X., Tao, X., and Wan, P.
\newblock Diffusing in the right space: A systematic study of latent
  diffusability.
\newblock \emph{arXiv preprint arXiv:2606.03578}, 2026.

\bibitem[Zhu et~al.(2026)Zhu, Qin, Zeng, Shi, Cai, Komura, and
  Kitamura]{zhu2026morae}
Zhu, Y., Qin, D., Zeng, Z., Shi, M., Cai, Y., Komura, T., and Kitamura, Y.
\newblock {MoRAE}: Flow-friendly self-supervised latents for text-to-motion
  generation.
\newblock \emph{arXiv preprint arXiv:2607.29180}, 2026.

\end{thebibliography}
\end{document}